\documentclass[letterpaper]{article} 
\usepackage[preprint]{aaai2027}  
\usepackage[hyphens]{url}  
\usepackage{graphicx} 
\usepackage{natbib}  
\usepackage{caption} 
\usepackage{amsmath,amssymb,amsfonts}

\usepackage{xcolor}
\usepackage{colortbl}
\usepackage{booktabs,multirow}
\usepackage{tabularx}
\usepackage{pifont}

\usepackage{xspace}
\usepackage{latexsym}
\usepackage{microtype}
\usepackage{placeins}

\newcommand{\method}{\textsc{AtFree}\xspace} 

\newcommand{\htwoo}{H\textsubscript{2}O\xspace}

\newcommand{\len}{\operatorname{len}}
\newcommand{\cost}{\operatorname{cost}}

\DeclareMathOperator*{\argmaxop}{arg\,max}

\title{AtFree: Evidence Selection Before Prefill for Long-Context LLM Inference}

\author{Quan Li, Qimei Cui\corresponding, Xinchen Lyu, Guoshun Nan, Xiaofeng Tao, Xinchen Zhang}
\affiliations{Beijing University of Posts and Telecommunications, Beijing, China\\
liquan@bupt.edu.cn, cuiqimei@bupt.edu.cn, lvxinchen@bupt.edu.cn\\
nanguo2021@bupt.edu.cn, taoxf@bupt.edu.cn, zhangxinchen@bupt.edu.cn}

\begin{document}

\maketitle
\pagestyle{plain}\thispagestyle{plain}

\begin{abstract}
Long-context large language models (LLMs) are increasingly used to interact with large document collections, including reports, research papers, and retrieved documents. Yet before generating the first token, a decoder-only LLM must process the full prompt during prefill, making long inputs slow and costly. Existing input-side selectors often score long-context chunks independently despite sparse and dispersed evidence, while key--value (KV) cache pruning operates on target-model states that become available only after the corresponding tokens have been processed. We introduce \method, an \emph{attention-free} input-side selector: it removes low-utility context before prefill without using target-model attention signals, hidden states, or KV-cache contents. The unmodified LLM then processes the retained context with native attention. \method first forms a high-recall chunk pool and then composes complementary spans under the remaining budget using a state-dependent ranker trained on evidence-derived oracle preferences. Its offline-trained rankers can be deployed efficiently on CPU servers and reused across model families. Under the shared quality-constrained sweep and a fixed target-model context limit, \method is empirically feasible under a 95\% score-retention criterion relative to Full Prompt in all 17 backbone--dataset pairs and records the largest observed end-to-end time-to-first-token (TTFT) speedup in 15. A disjoint Qwen3-8B calibration/evaluation split reproduces the same task-level pattern, and controlled ablations favor the complete composition policy over Stage~1-only and maximal marginal relevance (MMR)-based selection. Cross-task results suggest that achievable compression depends on evidence locality as well as context length, motivating policies that adapt to each input's evidence structure.
\end{abstract}

\begin{links}
\link{Code}{https://github.com/GGnhbd/AtFree}
\end{links}

\section{Introduction}
\label{sec:introduction}

Large language models (LLMs) with long-context capabilities support retrieval-augmented generation (RAG), multi-document question answering, and scientific document analysis. For long-input workloads, each prompt token is processed during \emph{prefill} to produce key--value (KV) states before generation begins. Consequently, longer contexts increase time-to-first-token (TTFT) and KV-cache memory use, even when only a small fraction of the input supports the answer.

\begin{figure}[!t]
\centering
\includegraphics[width=\columnwidth]{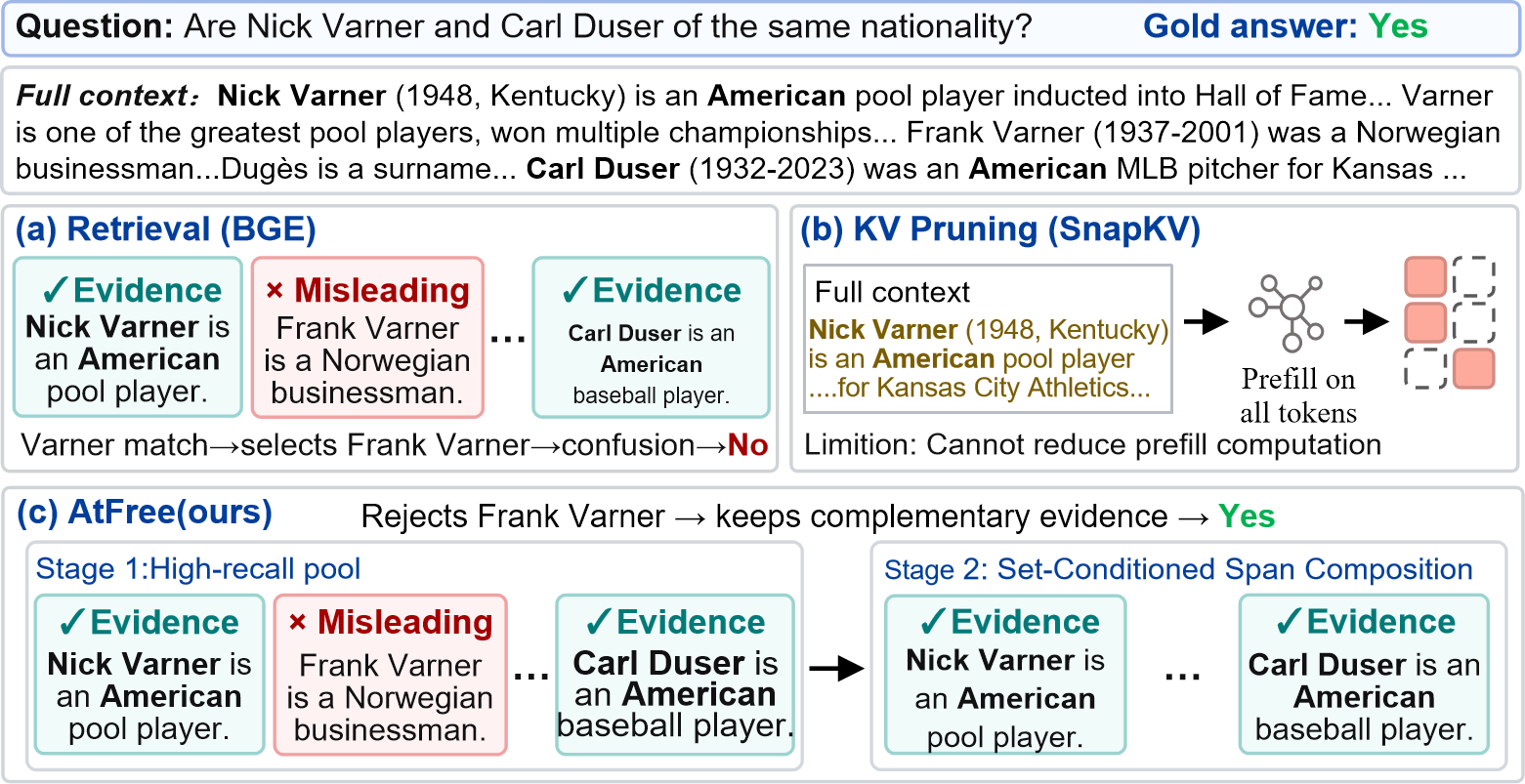}
\caption{Baseline comparison on a representative long-context question-answering example.}
\label{fig:motivation}
\end{figure}

Existing efforts to improve long-context efficiency span input-side context reduction, cache-side and model-side compression, and retrieval-based context selection. A remaining challenge is to preserve mutually supportive evidence before prefill without relying on target-model internals. Figure~\ref{fig:motivation} illustrates this gap. The dense retriever BGE-base-en-v1.5~\citep{bge} retains a high-similarity distractor with the same name, leading to entity confusion and a \emph{No} prediction. SnapKV~\citep{snapkv} prunes states only after the full context has been processed, so the corresponding prefill cost has already been incurred. The example shows that relevance-only ranking may retain distractors, whereas post-prefill pruning cannot recover the computation already spent on discarded content.

Research on annotator rationales treats supporting information as coherent input fragments that justify a prediction while retaining predictive information~\citep{rationales,rationalizing}. Building on this view, we distinguish direct-support chunks from bridge chunks. Direct-support chunks contain facts that explicitly support the answer, whereas bridge chunks introduce entities, relations, or intermediate facts needed to connect the question with other supporting spans~\citep{bridgereasoning}. A bridge chunk may have only moderate query similarity in isolation, yet become necessary when combined with evidence elsewhere in the context.

To quantify this evidence structure, we analyze 39{,}408 dataset-balanced, evidence-annotated QA examples used to construct the ranker splits. Directly aligned gold-evidence chunks account for only 14.6\% of all semantic chunks on average, corresponding to 2.29 of 15.64 chunks per example. These chunks form 1.96 disjoint local spans per example on average: 81.4\% of examples contain more than one such span, and the median span length is one chunk. The appendix reports these statistics by dataset. Thus, the evidence is not only sparse but also typically fragmented into short, separated units, making preservation a composition problem rather than a simple independent-ranking problem.

Motivated by this evidence structure, we formulate long-context reduction as \emph{budgeted, set-conditioned evidence composition} and implement it in \method. The method first constructs a high-recall chunk pool and then sequentially evaluates local spans according to their marginal utility given the selected set and remaining budget. The span composer is trained from greedy oracle trajectories that supervise the preference between the next selected span and alternatives at each state, while an explicit acquisition policy balances query coverage, novelty, reasoning-gap fill, document diversity, overlap, and token cost. Selection is performed before prefill using explicit input-side features and requires neither target-model signals nor an auxiliary neural forward pass. The retained spans are then processed by the unmodified target LLM with native attention.
 
Our contributions are threefold:
\begin{itemize}
\item Across four evidence-annotated training datasets, we identify and quantify sparse, fragmented evidence in long-context QA and characterize the trade-off between candidate reduction and annotated-evidence recall before prefill.

\item We propose \method, a two-stage selector that learns evidence-derived, set-conditioned span utility from oracle preferences and composes complementary spans under the remaining budget. It runs on CPU without auxiliary neural inference or target-model states.

\item Under the shared 95\% score-retention sweep, \method is empirically feasible in all 17 backbone--dataset pairs and records the largest observed end-to-end TTFT speedup in 15, including all eight evaluation-only pairs. A held-out Qwen3-8B study reproduces the same task-level pattern.

\end{itemize}

\section{Related Work}
\label{sec:related}

\paragraph{Input-side context reduction.}
These methods shorten prompts before prefill at token, sentence, or passage level to reduce target-model computation. Selective Context removes low-information units~\citep{selectivecontext}. The LLMLingua methods perform learned token selection or compression~\citep{llmlingua,longllmlingua,llmlingua2}. RECOMP applies extractive or abstractive compression~\citep{recomp}. CPC, Perception Compressor, and Provence use contextual ranking, retrieval-guided pruning, or joint reranking and pruning~\citep{cpc,perceptioncompressor,provence}. EHPC and SAGE select context using attention signals from partial-model or local-LLM inference~\citep{ehpc,sage}. Latent approaches encode context into learned representations~\citep{icae,xrag,500xcompressor}. RAM combines retained text with compressed representations, while COMI allocates compression budgets and merges tokens using marginal information gain~\citep{ram,comi}. TaC uses reasoning traces as compressed context~\citep{tac}. \method learns set-conditioned span preferences from evidence annotations to select complementary text spans before prefill.

\paragraph{Cache-side and model-side optimization.} \htwoo\ and SnapKV selectively retain KV states~\citep{h2o,snapkv}, while Quest and SlimInfer dynamically prune or reorganize them~\citep{quest,sliminfer}. StreamingLLM maintains a rolling KV cache with attention sinks, limiting the attention context during streaming inference~\citep{streamingllm}. DuoAttention and LServe exploit head-wise and structured attention sparsity, respectively~\citep{duoattention,lserve}, while CCA pools core tokens and LCA compresses latent states~\citep{cca,lca}. Other approaches reduce prefill computation through layer pruning or sparse attention~\citep{pop,vsprefill}. In contrast, \method shortens the input before prefill without modifying the target model's attention or KV cache.

\paragraph{RAG and context selection.}
RAG retrieves task-relevant evidence from external corpora through dense retrieval, multi-passage fusion, multi-hop search, and generation-aware ranking~\citep{rag,dpr,fid,ircot,rankrag}. Recent methods also move beyond independent ranking through query-adaptive diversity, joint passage selection, or multi-grained budget-aware retrieval~\citep{dfrag,setr,dmgrag}. Our setting begins after retrieval. LongBench supplies the source context, while corpus indexing and upstream retrieval remain outside the comparison. To isolate input reduction, we use BGE-base-en-v1.5~\citep{bge} as a controlled retrieve-then-generate baseline over the same chunks, budget, and target LLM. \method treats post-retrieval reduction as budgeted evidence composition rather than independent chunk ranking.

\section{Method}
\label{sec:method}

\subsection{Problem Formulation}
\label{sec:formulation}

We formulate long-context inference as a \emph{budgeted input-side context selection} problem. Let $f_\theta$ denote a decoder-only LLM with tokenizer $\tau$, and let $q$ denote the task query. Given a long context $x$, we partition it in document order into $n$ non-overlapping, sentence-aligned chunks $\mathbf{c} = (c_1, \ldots, c_n)$. Each chunk $c_i$ has a character span $(s_i, e_i)$, token length $\ell_i$, and input-side feature vector $\phi_i \in \mathbb{R}^d$. It is also assigned a source-document group
identifier for cross-document diversity. A span $g=(c_{j_1},\ldots,c_{j_\ell})$ groups Stage~1 survivors. For local spans, consecutive anchors differ by at most two in their original order indices. The full prompt length before selection is
$T_{\mathrm{full}} = \len_\tau(q) + \sum_i \ell_i$, where $\len_\tau(q)$ includes the query tokens and fixed prompt-template overhead.

Given a token budget $B < T_{\mathrm{full}}$, we seek a set of non-overlapping spans $\mathcal{G}=\{g_1,\ldots,g_m\}$ maximizing downstream utility subject to the budget:
\begin{equation}
\label{eq:budget-objective}
\begin{aligned}
\mathcal{G}^{*} &= \argmaxop_{\mathcal{G}} \; U_\theta\!\bigl(\mathrm{Compose}(q, \mathcal{G})\bigr) \\
      &\quad \text{s.t.} \quad
      \len_\tau\!\bigl(\mathrm{Compose}(q, \mathcal{G})\bigr) \le B, \\
      &\phantom{\text{s.t.} \quad}
      g_a \cap g_b = \varnothing \;\; \forall\, a \neq b,
\end{aligned}
\end{equation}
where $\operatorname{Compose}(\cdot)$ assembles the query and selected spans in original document order, and $U_\theta(\cdot)$ denotes downstream task quality. Exact optimization is impractical because evaluating candidate subsets requires target-model inference, while independent relevance ranking cannot explicitly account for evidence complementarity. AtFree approximates this objective through recall-oriented chunk filtering followed by budgeted, set-conditioned span composition before prefill.

\subsection{Two-Stage Input-Side Selection}
\label{sec:selection}

\begin{figure}[t]
\centering
\includegraphics[width=\columnwidth]{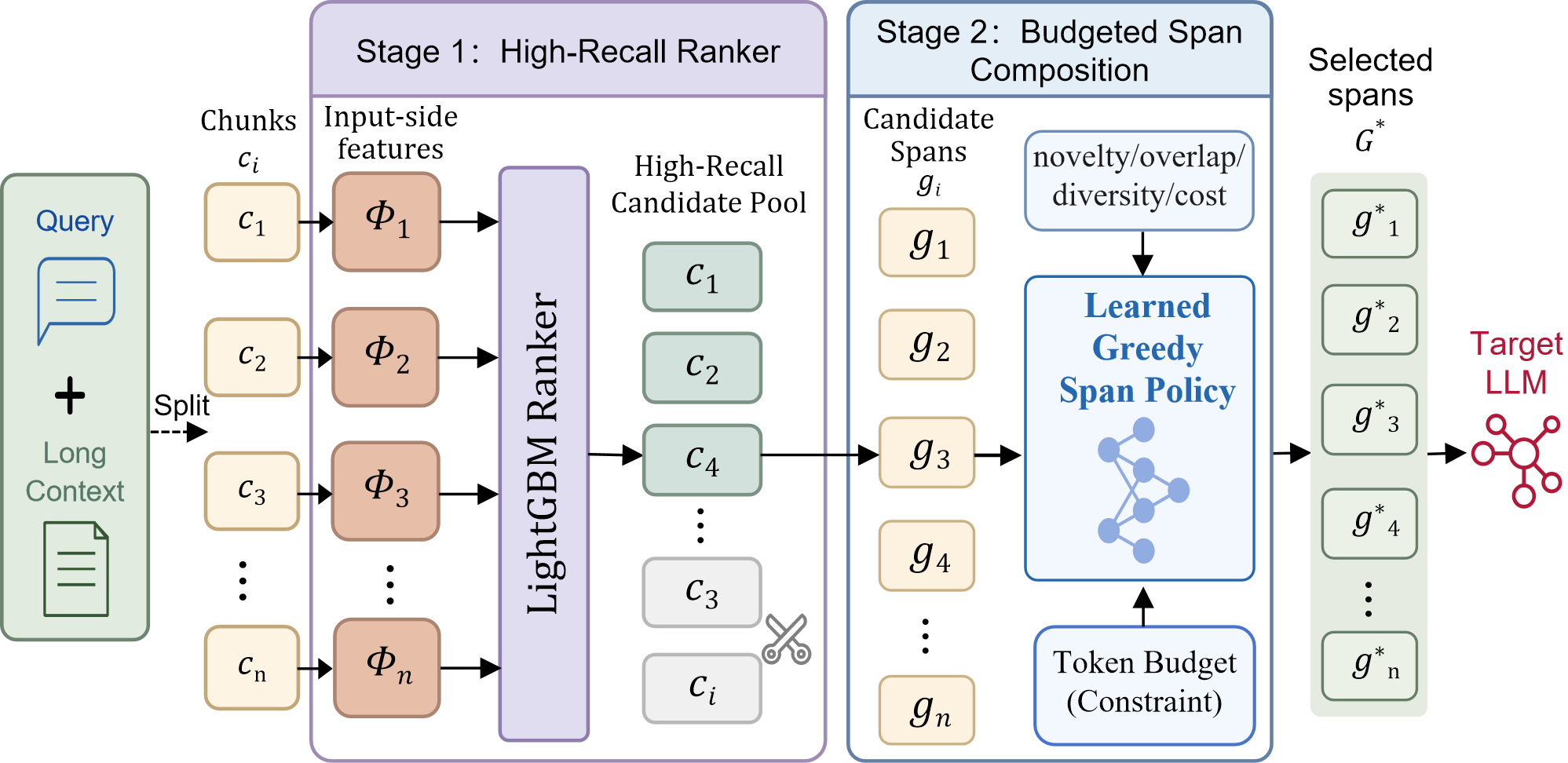}
\caption{Overview of the \method architecture.}
\label{fig:overview}
\end{figure}

\method uses a recall-oriented chunk filter followed by a set-conditioned span composer (Figure~\ref{fig:overview}).

\paragraph{Input-side features.}
Stage~1 represents each chunk with 33 input-side features covering lexical query relevance, entity and factual cues, structural position, local continuity, and token cost. Stage~2 represents each candidate span with 35 features, including aggregate relevance, fragmentation, entity connectivity, reasoning-gap fill, signature novelty, overlap with the selected set, remaining budget, and cross-document coverage. The selection-state features are recomputed after each step, allowing the span scorer to adapt to the evolving selected set. All features are computed from the query and context without target-model access. We select 33 and 35 features from over 60 and 100 candidates, respectively, on validation data.

\paragraph{Stage~1: Recall-oriented chunk filtering.}
\label{sec:stage1}
Because discarded chunks cannot anchor Stage~2 spans, Stage~1 prioritizes recall. Its LightGBM ranker~\citep{lightgbm} assigns $r_i^{(1)}=h_1(\phi_i)$ and retains the top $\rho_1=0.70$ fraction. We select $\rho_1$ on validation data and fix it before evaluation, achieving 95.14\% must-keep recall and 89.90\% full-must coverage on the held-out ranker test split.

\paragraph{Stage~2: Set-conditioned span composition.}
\label{sec:stage2}
Independent top-$k$ selection may retain redundant query-similar chunks while overlooking individually weak but complementary evidence. Stage 2 addresses both limitations by estimating each candidate's utility conditioned on the evolving selected set. We construct candidates from the Stage~1 survivors. Local spans group one to five nearby anchors subject to order-gap and token-cost constraints. Multi-document inputs also admit cross-document pairs. A grouped LightGBM ranker $h_2$ scores each span using its static descriptors and the current selection state:
$r^{(2)}(g \mid S) = h_2(\psi(g, S))$. We combine this score with six explicit terms:
\begin{equation}
\label{eq:acquisition}
\begin{aligned}
a(g \mid S)
    &= w_r\,r^{(2)}(g \mid S) + w_q\,\mathrm{qcov}(g) +\\
    & w_n\,\mathrm{nov}(g, S) + w_{rg}\,\mathrm{gap}(g, S) +\\
    & w_d\,\mathrm{div}(g, S) - w_o\,\mathrm{ovlp}(g, S) - w_c\,\cost(g).
\end{aligned}
\end{equation}
Here $\mathrm{qcov}$ rewards query coverage, $\mathrm{nov}$ rewards signature tokens beyond $S$, $\mathrm{gap}$ rewards reasoning-gap fill, $\mathrm{div}$ rewards new documents, $\mathrm{ovlp}$ penalizes overlap, and $\cost$ penalizes token use. All six explicit terms lie in $[0,1]$, with $\cost\in(0,1]$. The weights $(w_r,w_q,w_n,w_{rg},w_d,w_o,w_c)=(0.26,0.58,0.30,0.22,0.18,0.55,0.34)$ are selected on validation data and fixed across datasets and target backbones. The learned score captures relative span preferences, while the explicit terms balance relevance, coverage, redundancy, diversity, and cost during greedy selection. At each step, the selector adds the highest-scoring non-overlapping span that fits the remaining budget. See the appendix.

\paragraph{Implementation.}
We segment each context at sentence boundaries into chunks of at most 200 tokens. Stage~2 spans may contain up to five anchors and are capped at 384 tokens. Span costs and the remaining budget are computed with the target model's tokenizer after applying the task-specific prompt template. A span is selected only if its complete tokenized contribution fits within the remaining budget. Stage~2 ranks a compact candidate list constructed from the Stage~1 survivors. The appendix specifies the shortlist configuration and the fixed candidate-range adjustment for contexts organized as multiple document entries. This adjustment is fixed before test evaluation. The main experiments reuse the same rankers, composer, and acquisition weights.

\begin{figure*}[t]
\centering
\includegraphics[width=\textwidth]{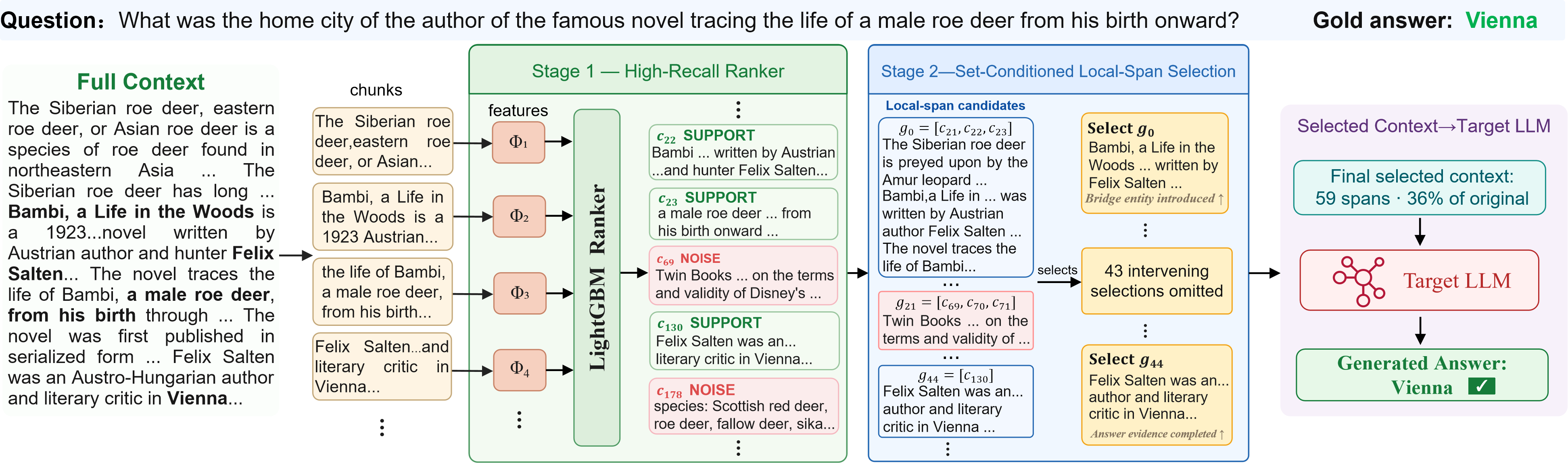}
\caption{Case study of set-conditioned span composition on a two-hop HotpotQA example: Stage~1 retains a high-recall chunk pool, Stage~2 sequentially selects complementary local spans under the token budget, and the retained spans are restored to their original order before target-LLM inference.}
\label{fig:case_study}
\end{figure*}

\subsection{Evidence-Derived Preference Supervision}

Stage 1 learns graded chunk relevance from annotated evidence, while Stage 2 learns state-conditioned span preferences. At each offline rollout step $t$, we define an evidence-derived oracle utility:
\begin{equation}
u_t(g)=\mathcal{E}(g)+\mathcal{C}(g,S_t)
+\mathcal{P}(g)-\mathcal{R}(g,S_t,B_t),
\label{eq:oracle_utility}
\end{equation}
where $S_t$ is the selected set and $B_t$ is the remaining budget. $\mathcal{E}$ rewards annotated evidence and answer coverage, $\mathcal{C}$ captures complementarity through novelty, reasoning-gap fill, connectivity, and document diversity, $\mathcal{P}$ encodes query relevance and span structure, and $\mathcal{R}$ penalizes redundancy
and token cost. This utility serves as a surrogate for downstream quality.

The oracle selects the feasible span $g_t^*=\arg\max_{g\in\mathcal{F}_t}u_t(g)$, where $\mathcal{F}_t$ contains non-overlapping spans within budget. Each step forms a ranking group with the oracle choice and up to five alternatives, graded by their utility deficits $d_t(g)=u_t(g_t^*)-u_t(g)$. The oracle choice receives grade 4, while alternatives receive grades 3--0 with increasing deficits. Stage 2 is trained on these preferences using only deployable features; gold annotations and reference answers are unavailable at inference.

\subsection{Deployment}
\label{sec:deploy}

After selection, the retained spans are restored to their original document order and combined with the query using the task-specific prompt template. Both rankers are trained and executed on CPU without fine-tuning the target LLM or accessing its internals, allowing the selector to work with unmodified decoder-only models, including those accessed through hosted APIs. The selector does not invoke the target model, and its latency is included in the reported end-to-end TTFT. Each selection step records feature scores, candidate scores, retained spans, and budget states for auditing.

\section{Experiments}
\label{sec:experiments}
 
\begin{table*}[t]
  \centering
  \begingroup
  \setlength{\fboxsep}{1.2pt}
  \newcommand{\scorebox}[1]{\colorbox{gray!15}{\strut #1}}
  \setlength{\tabcolsep}{2.2pt}
  \fontsize{8.5}{10}\selectfont

  \begin{tabular*}{\textwidth}{@{\extracolsep{\fill}}ll rr rr rr rr rr rr@{}}
  \toprule
  & & \multicolumn{2}{c}{\textbf{HotpotQA}$^\ddagger$}
    & \multicolumn{2}{c}{\textbf{MuSiQue}$^\ddagger$}
    & \multicolumn{2}{c}{\textbf{MultiFieldQA\_en}}
    & \multicolumn{2}{c}{\textbf{TriviaQA}}
    & \multicolumn{2}{c}{\textbf{2WikiMQA}$^\ddagger$}
    & \multicolumn{2}{c}{\textbf{SAMSum}} \\
  \cmidrule(lr){3-4}\cmidrule(lr){5-6}\cmidrule(lr){7-8}
  \cmidrule(lr){9-10}\cmidrule(lr){11-12}\cmidrule(lr){13-14}
  \textbf{Model} & \textbf{Method}
    & TTFT-S & F1  & TTFT-S & F1  & TTFT-S & F1
    & TTFT-S & F1  & TTFT-S & F1  & TTFT-S & R-L \\
  \midrule
  \multirow{9}{*}{\rotatebox[origin=c]{90}{\textbf{Qwen3-8B}}}
  & Full Prompt
    & 1.00$\times$ & \scorebox{60.6}
    & 1.00$\times$ & \scorebox{35.1}
    & 1.00$\times$ & \scorebox{54.9}
    & 1.00$\times$ & \scorebox{88.1}
    & 1.00$\times$ & \scorebox{45.5}
    & 1.00$\times$ & \scorebox{36.5} \\
  & BGE
    & 2.11$\times$ & \scorebox{59.7}
    & 2.46$\times$ & \scorebox{34.4}
    & 1.56$\times$ & \scorebox{55.0}
    & 2.09$\times$ & \scorebox{85.9}
    & 1.72$\times$ & \scorebox{44.9}
    & 1.43$\times$ & \scorebox{35.4} \\
  & LLMLingua-2
    & 0.98$\times$ & \scorebox{60.5}
    & 1.12$\times$ & \scorebox{34.1}
    & 0.96$\times$ & \scorebox{55.5}
    & 2.52$\times$ & \scorebox{86.5}
    & 1.06$\times$ & \scorebox{43.4}
    & 1.13$\times$ & \scorebox{34.7} \\
  & LongLLMLingua
    & 0.48$\times$ & \scorebox{60.3}
    & 0.50$\times$ & \scorebox{35.0}
    & ---$^\S$ & ---$^\S$
    & 0.86$\times$ & \scorebox{86.1}
    & 0.48$\times$ & \scorebox{43.7}
    & 0.49$\times$ & \scorebox{34.7} \\
  & Provence
    & 0.82$\times$ & \scorebox{58.7}
    & 0.89$\times$ & \scorebox{33.8}
    & 0.81$\times$ & \scorebox{54.3}
    & 0.34$\times$ & \scorebox{85.7}
    & 0.91$\times$ & \scorebox{45.7}
    & 0.52$\times$ & \scorebox{35.1} \\
  & RECOMP
    & 1.78$\times$ & \scorebox{58.8}
    & \textbf{2.51}$\times$ & \scorebox{36.2}
    & 1.81$\times$ & \scorebox{52.3}
    & 2.73$\times$ & \scorebox{85.2}
    & 1.82$\times$ & \scorebox{44.3}
    & 2.31$\times$ & \scorebox{34.8} \\
  & SnapKV
    & 1.05$\times$ & \scorebox{60.7}
    & 1.03$\times$ & \scorebox{35.1}
    & 1.05$\times$ & \scorebox{55.1}
    & 1.03$\times$ & \scorebox{87.8}
    & 1.03$\times$ & \scorebox{45.1}
    & 1.02$\times$ & \scorebox{35.2} \\
  & StreamingLLM
    & 1.09$\times$ & \scorebox{59.2}
    & 1.07$\times$ & \scorebox{34.8}
    & 1.14$\times$ & \scorebox{52.4}
    & 1.10$\times$ & \scorebox{86.0}
    & 1.15$\times$ & \scorebox{43.8}
    & 1.11$\times$ & \scorebox{34.9} \\
  & \textbf{AtFree (Ours)}
    & \textbf{2.67}$\times$ & \scorebox{61.0}
    & 2.45$\times$           & \scorebox{34.1}
    & \textbf{1.87}$\times$ & \scorebox{54.0}
    & \textbf{4.17}$\times$ & \scorebox{86.8}
    & \textbf{1.93}$\times$ & \scorebox{44.1}
    & \textbf{3.36}$\times$ & \scorebox{34.8} \\
  \midrule
  \multirow{9}{*}{\rotatebox[origin=c]{90}{\textbf{Llama-3.1-8B}}}
  & Full Prompt
    & 1.00$\times$ & \scorebox{55.4}
    & 1.00$\times$ & \scorebox{31.3}
    & 1.00$\times$ & \scorebox{56.2}
    & 1.00$\times$ & \scorebox{89.9}
    & 1.00$\times$ & \scorebox{47.1}
    & ---$^\dagger$ & ---$^\dagger$ \\
  & BGE
    & 1.73$\times$ & \scorebox{55.5}
    & 1.78$\times$ & \scorebox{30.2}
    & 1.36$\times$ & \scorebox{55.2}
    & 2.12$\times$ & \scorebox{88.9}
    & 1.28$\times$ & \scorebox{47.5}
    & ---$^\dagger$ & ---$^\dagger$ \\
  & LLMLingua-2
    & 0.99$\times$ & \scorebox{53.8}
    & 1.01$\times$ & \scorebox{30.1}
    & 1.00$\times$ & \scorebox{55.2}
    & 2.10$\times$ & \scorebox{88.0}
    & 0.92$\times$ & \scorebox{45.3}
    & ---$^\dagger$ & ---$^\dagger$ \\
  & LongLLMLingua
    & 0.45$\times$ & \scorebox{55.6}
    & 0.45$\times$ & \scorebox{31.0}
    & 0.44$\times$ & \scorebox{54.8}
    & 0.62$\times$ & \scorebox{89.6}
    & 0.45$\times$ & \scorebox{45.7}
    & ---$^\dagger$ & ---$^\dagger$ \\
  & Provence
    & 0.79$\times$ & \scorebox{54.3}
    & 0.83$\times$ & \scorebox{29.7}
    & 0.78$\times$ & \scorebox{55.1}
    & 0.35$\times$ & \scorebox{88.1}
    & 0.82$\times$ & \scorebox{48.0}
    & ---$^\dagger$ & ---$^\dagger$ \\
  & RECOMP
    & 1.53$\times$ & \scorebox{55.9}
    & 2.01$\times$ & \scorebox{29.8}
    & 1.47$\times$ & \scorebox{53.9}
    & 2.52$\times$ & \scorebox{86.5}
    & 1.63$\times$ & \scorebox{47.5}
    & ---$^\dagger$ & ---$^\dagger$ \\
  & SnapKV
    & 0.59$\times$ & \scorebox{55.1}
    & 0.57$\times$ & \scorebox{30.9}
    & ---$^\S$ & ---$^\S$
    & 0.59$\times$ & \scorebox{89.9}
    & ---$^\S$ & ---$^\S$
    & ---$^\dagger$ & ---$^\dagger$ \\
  & StreamingLLM
    & 1.06$\times$ & \scorebox{55.0}
    & 1.05$\times$ & \scorebox{30.2}
    & 1.10$\times$ & \scorebox{55.3}
    & 1.08$\times$ & \scorebox{89.4}
    & 1.08$\times$ & \scorebox{44.9}
    & ---$^\dagger$ & ---$^\dagger$ \\
  & \textbf{AtFree (Ours)}
    & \textbf{2.03}$\times$ & \scorebox{56.0}
    & \textbf{3.40}$\times$ & \scorebox{30.0}
    & \textbf{1.51}$\times$ & \scorebox{55.0}
    & \textbf{2.88}$\times$ & \scorebox{89.5}
    & \textbf{1.73}$\times$ & \scorebox{47.4}
    & ---$^\dagger$ & ---$^\dagger$ \\
  \midrule
  \multirow{9}{*}{\rotatebox[origin=c]{90}{\textbf{Mistral-7B}}}
  & Full Prompt
    & 1.00$\times$ & \scorebox{50.2}
    & 1.00$\times$ & \scorebox{26.8}
    & 1.00$\times$ & \scorebox{50.9}
    & 1.00$\times$ & \scorebox{87.6}
    & 1.00$\times$ & \scorebox{36.0}
    & 1.00$\times$ & \scorebox{24.2} \\
  & BGE
    & 1.83$\times$ & \scorebox{47.9}
    & 1.70$\times$ & \scorebox{26.6}
    & 1.61$\times$ & \scorebox{51.0}
    & 2.18$\times$ & \scorebox{89.9}
    & \textbf{2.39}$\times$ & \scorebox{37.1}
    & 2.69$\times$ & \scorebox{25.1} \\
  & LLMLingua-2
    & 0.88$\times$ & \scorebox{50.2}
    & 0.95$\times$ & \scorebox{26.0}
    & 1.11$\times$ & \scorebox{51.7}
    & 1.35$\times$ & \scorebox{86.4}
    & 1.19$\times$ & \scorebox{37.3}
    & 1.64$\times$ & \scorebox{27.8} \\
  & LongLLMLingua
    & 0.48$\times$ & \scorebox{48.8}
    & 0.48$\times$ & \scorebox{26.7}
    & 0.46$\times$ & \scorebox{48.8}
    & 0.75$\times$ & \scorebox{88.8}
    & 0.46$\times$ & \scorebox{36.0}
    & 0.47$\times$ & \scorebox{24.1} \\
  & Provence
    & 0.89$\times$ & \scorebox{47.7}
    & 0.91$\times$ & \scorebox{26.9}
    & 0.83$\times$ & \scorebox{49.8}
    & 0.34$\times$ & \scorebox{87.3}
    & 0.88$\times$ & \scorebox{38.8}
    & 0.63$\times$ & \scorebox{27.4} \\
  & RECOMP
    & 2.04$\times$ & \scorebox{48.0}
    & 2.13$\times$ & \scorebox{27.0}
    & 1.72$\times$ & \scorebox{49.6}
    & 2.74$\times$ & \scorebox{87.7}
    & 2.21$\times$ & \scorebox{38.1}
    & 3.20$\times$ & \scorebox{24.7} \\
  & SnapKV
    & 0.91$\times$ & \scorebox{49.6}
    & 0.93$\times$ & \scorebox{26.1}
    & 0.91$\times$ & \scorebox{48.8}
    & 0.93$\times$ & \scorebox{87.6}
    & 0.90$\times$ & \scorebox{35.9}
    & 0.92$\times$ & \scorebox{24.3} \\
  & StreamingLLM
    & 1.05$\times$ & \scorebox{49.0}
    & 1.03$\times$ & \scorebox{26.0}
    & 1.09$\times$ & \scorebox{50.4}
    & 1.06$\times$ & \scorebox{87.0}
    & 1.08$\times$ & \scorebox{35.6}
    & 1.05$\times$ & \scorebox{28.3} \\
  & \textbf{AtFree (Ours)}
    & \textbf{2.61}$\times$ & \scorebox{48.2}
    & \textbf{3.82}$\times$ & \scorebox{26.5}
    & \textbf{2.18}$\times$ & \scorebox{51.3}
    & \textbf{4.18}$\times$ & \scorebox{89.2}
    & 2.30$\times$ & \scorebox{37.0}
    & \textbf{5.95}$\times$ & \scorebox{30.4} \\
  \bottomrule
  \end{tabular*}
\caption{LongBench results under the shared quality-constrained operating-point sweep (Score-Ret~$\geq95$). TTFT-S is end-to-end speedup over Full Prompt, and F1 and R-L are percentages. Shading indicates feasibility. Bold marks the fastest reported feasible compressed method per backbone--dataset pair. $\ddagger$~In-domain training dataset. $\dagger$~Excluded due to degenerate Full Prompt performance (R-L=7.2). $\S$~No feasible evaluated budget.}
\label{tab:main_retrieval}
  \endgroup
\end{table*}

\subsection{Experimental Setup}

\paragraph{Datasets and Models.}
We evaluate ten LongBench~\citep{longbench} datasets: HotpotQA, 2WikiMQA, MuSiQue, MultiFieldQA\_en, TriviaQA, Qasper, NarrativeQA, QMSum, MultiNews, and SAMSum. The primary table covers HotpotQA, 2WikiMQA, MuSiQue, MultiFieldQA\_en, TriviaQA, and SAMSum under a common quality-constrained protocol. Qasper and QMSum provide scope checks, while NarrativeQA and MultiNews test more globally distributed evidence or heavier synthesis. The selector is trained on balanced official splits of HotpotQA, 2WikiMQA, MuSiQue, and text-only Qasper, with 26{,}408 training, 6{,}500 validation, and 6{,}500 test examples. The other six datasets are evaluation-only, so results on the four training datasets are in-domain. We evaluate Qwen3-8B~\citep{qwen3}, Llama-3.1-8B-Instruct~\citep{llama3}, and Mistral-7B-Instruct-v0.3~\citep{mistral} with greedy decoding and official LongBench prompts.

\paragraph{Baselines.}
We compare \method with BGE-base-en-v1.5~\citep{bge}, input-side compression methods LLMLingua-2~\citep{llmlingua2}, LongLLMLingua~\citep{longllmlingua}, Provence~\citep{provence}, and extractive RECOMP~\citep{recomp}, and KV-cache methods SnapKV~\citep{snapkv} and StreamingLLM~\citep{streamingllm}. For Qwen3-8B, we adapt StreamingLLM's KV-eviction hook to the Qwen2 attention interface. SnapKV uses FlashAttention-2~\citep{flashattention2} on Qwen3-8B and Mistral-7B, but requires eager attention on Llama-3.1-8B due to implementation incompatibility.

\paragraph{Implementation Details.}
Both \method rankers are LightGBM~\citep{lightgbm} models trained on CPU with grouped learning-to-rank objectives. Stage~1 uses LambdaRank and is validated by normalized discounted cumulative gain (NDCG)@5, @10, and @20. Stage~2 uses the \texttt{rank\_xendcg} objective with the relevance grades described in the \emph{Evidence-Derived Preference Supervision} subsection and is trained on span candidates constructed from the Stage~1 survivor pool. For both rankers, we use a learning rate of 0.05, \texttt{num\_leaves}=255, \texttt{max\_depth}=10, and up to 3{,}000 boosting rounds with early stopping of 200 rounds. The primary results, efficiency analysis, and non-feature-ablation variants reuse the same 35-feature Stage~2 ranker and acquisition weights. The candidate-range adjustment is selected on validation data and fixed before test evaluation.

\paragraph{Evaluation Protocol.}
Within each backbone, methods share the checkpoint, tokenizer, prompt template, generation settings, evaluation samples, and 32{,}768-token limit. Budgets use the complete task prompt tokenized by the target model. Each primary task has 200 examples except MultiFieldQA\_en with 150. Input-side methods use the same source context within this limit, while Full Prompt is truncated when necessary. Primary-table TTFT is the per-example mean over one fixed-set pass on an NVIDIA A100-SXM4-40GB GPU, with Full Prompt as the quality and latency reference.

\begin{figure*}[t]
\centering
\includegraphics[width=0.48\textwidth]{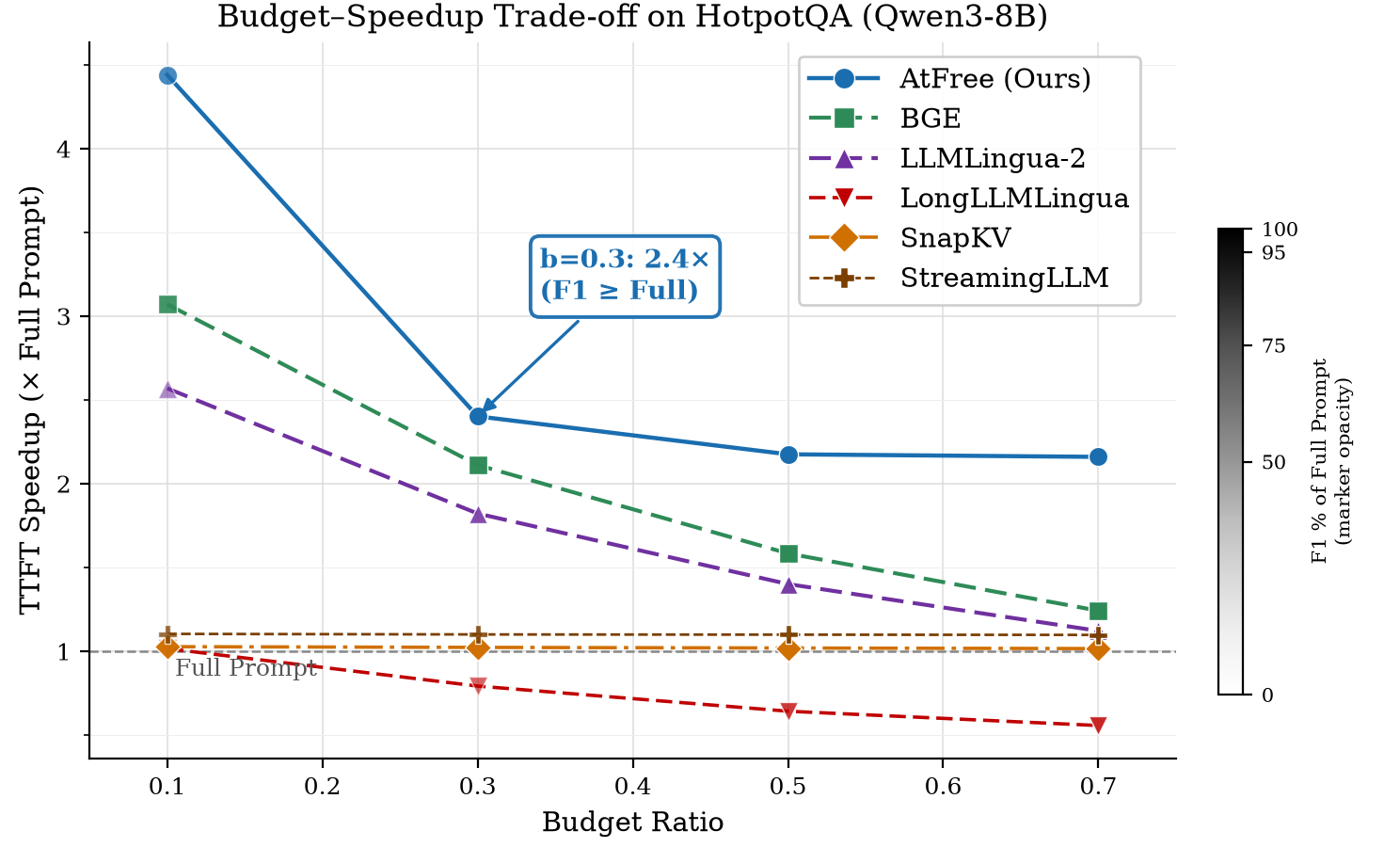}
\hfill
\includegraphics[width=0.48\textwidth]{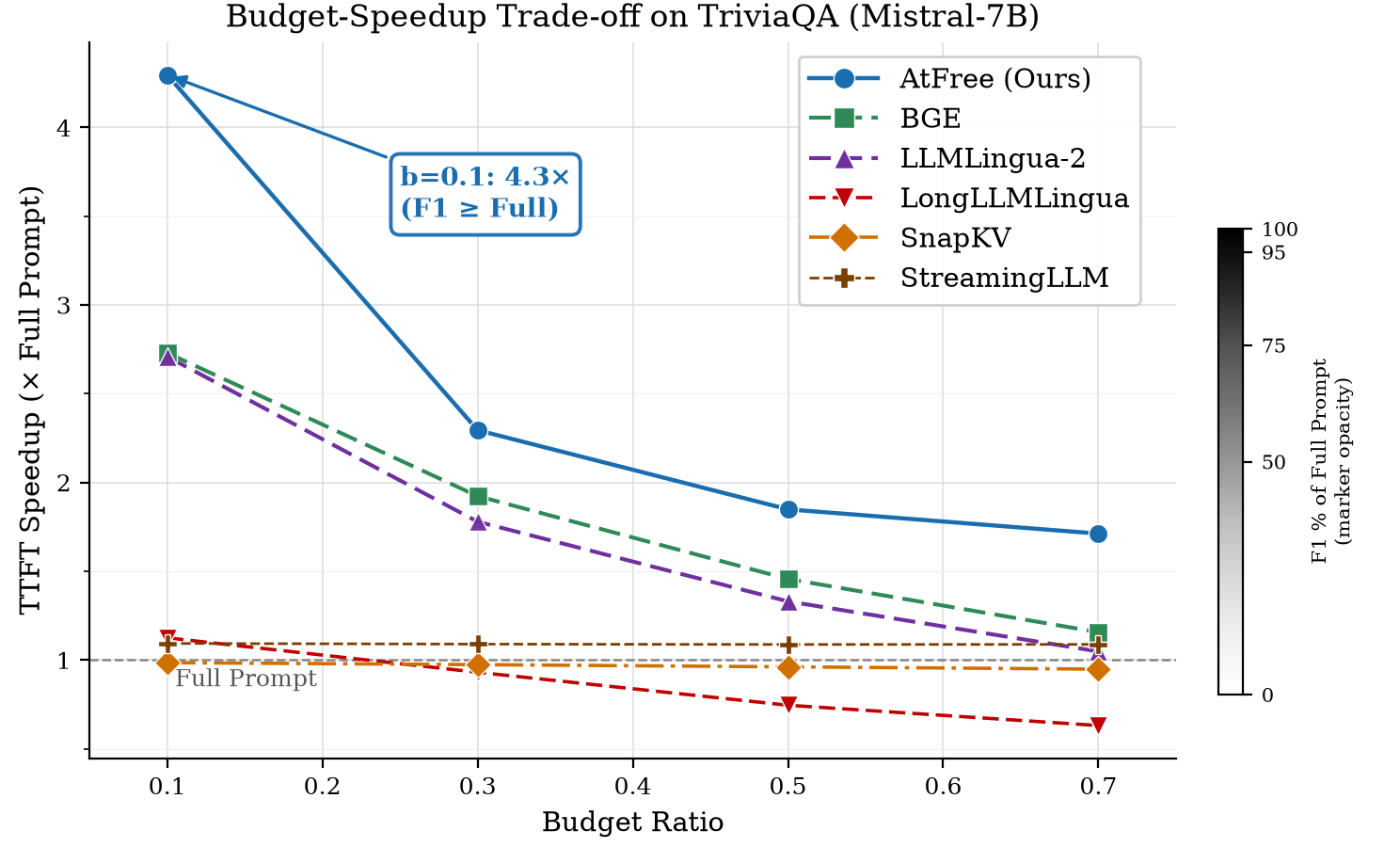}
\caption{Quality--efficiency trade-offs under different budgets. Marker opacity denotes token-F1 retention.}
\label{fig:budget_tradeoff}
\end{figure*}

We define
$\mathrm{Score\text{-}Ret}
=100\times\mathrm{Score}_{\mathrm{method}}/
\mathrm{Score}_{\mathrm{Full}}$, where Score denotes token F1 for QA and ROUGE-L for summarization.
For each compressed method, $b$ is a method-specific retention ratio controlling the input budget for input-side methods, the KV-cache capacity for SnapKV, or the recent-cache allocation for StreamingLLM with four fixed sink tokens. Larger values indicate less aggressive reduction. All compressed methods follow the same quality-constrained sweep. On a fixed 10\% pilot subset, we evaluate $b\in\{0.1,0.3,0.5,0.7,0.9\}$ and let $b_p$ be the smallest value satisfying $\mathrm{Score\text{-}Ret}\geq95$. The main sweep starts from $\max(0.1,b_p-0.1)$ and increases $b$ by 0.1 until the constraint is reached. An operating point is empirically feasible when it satisfies $\mathrm{Score\text{-}Ret}\geq95$ in this sweep. Table~\ref{tab:main_retrieval} reports the smallest empirically feasible operating point observed for each compressed method. Settings with no qualifying evaluated point are marked infeasible. The \emph{Held-Out Operating-Point Evaluation} section of the appendix reports representative pilot sweeps and also evaluates operating-point transfer on Qwen3-8B by selecting $b$ on a fixed 20\% calibration split and applying it unchanged to the disjoint 80\% evaluation split. Score-Ret may exceed 100 when reduction removes distractors or preserves evidence lost to Full Prompt truncation; the latter case reflects the truncated reference rather than a quality gain from compression. Figure~\ref{fig:budget_tradeoff} illustrates these trade-offs.

\subsection{Main Results}
\label{sec:main_results}

\paragraph{Overall performance.} Under the shared sweep protocol, \method is empirically feasible in all 17 backbone--dataset pairs and records the largest observed end-to-end TTFT speedup in 15. The two exceptions are Qwen3-8B on MuSiQue (RECOMP: 2.51$\times$ vs.\ \method: 2.45$\times$) and Mistral-7B on 2WikiMQA (BGE: 2.39$\times$ vs.\ \method: 2.30$\times$). In the disjoint Qwen3-8B evaluation against five compressed baselines and Full Prompt, \method remains feasible on all six tasks and achieves the largest feasible TTFT speedup on five, with MuSiQue as the only exception (see the Held-Out Operating-Point Evaluation section of the appendix). Figure~\ref{fig:case_study} illustrates the selection mechanism: Stage~1 removes distracting chunks, while Stage~2 retains the complementary evidence required for the answer.

\paragraph{Cross-task and cross-model results.}
\method achieves the largest observed TTFT speedup among feasible methods in all eight evaluation-only settings in Table~\ref{tab:main_retrieval}. Together with the scope results and the aggregated quality--efficiency analysis in the appendix (\emph{Scope Results on Additional LongBench Tasks} and \emph{Aggregated Quality--Efficiency Pareto Analysis}), the primary results indicate that achievable compression varies with evidence locality as well as input length. Tasks with compact evidence support allow greater input reduction. For example, with Llama-3.1-8B, \method retains 3\% of Full Prompt tokens on NarrativeQA while meeting the quality criterion, but retains 14\% on MultiNews without meeting it. This cross-task variation motivates evidence-dispersion-aware routing rather than a uniform compression policy.

\paragraph{Input reduction.}
Across the 17 primary-table \method cells, final prompts contain an average of 29.1\% of the untruncated source tokens (3.2k versus 11.3k tokens, macro-averaged across cells). These counts use the full source input before Full Prompt applies the 32{,}768-token model limit. Relative to the post-truncation Full Prompt input, the reduction is smaller. Table~\ref{tab:main_retrieval} reports the corresponding TTFT speedups. Table~\ref{tab:efficiency} provides a controlled latency breakdown at the selected operating points, including online
selection overhead.

\subsection{Efficiency Breakdown}
\label{sec:efficiency}

\begin{table}[t]
\centering
\small
\setlength{\tabcolsep}{3pt}
\begin{tabular*}{\columnwidth}
{@{\extracolsep{\fill}}l ccc ccc@{}}
\toprule
& \multicolumn{3}{c}{\textbf{HotpotQA}}
& \multicolumn{3}{c}{\textbf{TriviaQA}} \\
\cmidrule(lr){2-4}
\cmidrule(lr){5-7}
\textbf{Method} & Proc. & LM & E2E & Proc. & LM & E2E \\
\midrule
Full Prompt
& 0.135 & 1.744 & 1.879
& 0.129 & 1.596 & 1.725 \\
\midrule
BGE
& 0.473 & 0.525 & 0.998
& 0.429 & 0.420 & 0.849 \\
LLMLingua-2
& 0.405 & 1.465 & 1.870
& 0.327 & 0.370 & 0.697 \\
LongLLMLingua
& 2.075 & 1.728 & 3.804
& 1.698 & \textbf{0.261} & 1.959 \\
SnapKV
& \textbf{0.046} & 1.803 & 1.848
& \textbf{0.043} & 1.637 & 1.680 \\
StreamingLLM$^\dagger$
& --- & 1.728 & 1.728
& --- & 1.565 & 1.565 \\
\midrule
\method
& 0.248 & \textbf{0.517} & \textbf{0.766}
& 0.161 & 0.304 & \textbf{0.466} \\
\bottomrule
\end{tabular*}
\caption{Controlled per-sample latency (s) on Qwen3-8B with
FlashAttention-2 and bfloat16 on one A100-SXM4-40GB GPU. Values are means over three passes of the same 200 examples after five untimed warm-up examples. Proc., LM, and E2E denote preprocessing, target-model TTFT, and total TTFT. $\dagger$~Preprocessing is included in LM. Bold marks the lowest value among compressed methods in each column.}
\label{tab:efficiency}
\end{table}
\begin{table}[t]
\centering
\small

\setlength{\tabcolsep}{2.7pt}
\begin{tabular}{lccc}
\toprule
\textbf{Variant} & \textbf{HotpotQA} & \textbf{MultiFieldQA\_en} & \textbf{Qasper} \\
\midrule
\multicolumn{4}{l}{\textit{Llama-3.1-8B-Instruct}} \\
\rowcolor{gray!12}
Full Prompt              & 55.4 & 56.2 & 46.1 \\
V1:~~Stage 1 only        & 52.1 & 52.7 & 42.6 \\
V2:~~Stage 1 + MMR       & 54.8 & \textbf{56.3} & 41.4 \\
V3:~~Stage 1 + Stage 2   & 55.4 & 52.9 & 42.4 \\
V4:~~Full AtFree         & \textbf{56.0} & 56.0 & \textbf{43.5} \\
\midrule
\multicolumn{4}{l}{\textit{Mistral-7B-Instruct-v0.3}} \\
\rowcolor{gray!12}
Full Prompt              & 50.2 & 50.9 & 39.0 \\
V1:~~Stage 1 only        & 47.6 & 48.6 & 34.8 \\
V2:~~Stage 1 + MMR       & 44.3 & 51.0 & 37.1 \\
V3:~~Stage 1 + Stage 2   & 45.8 & 46.8 & 37.6 \\
V4:~~Full AtFree         & \textbf{48.2} & \textbf{51.3} & \textbf{38.3} \\
\midrule
\multicolumn{4}{l}{\textit{Qwen3-8B}} \\
\rowcolor{gray!12}
Full Prompt              & 60.6 & 54.9 & 48.3 \\
V1:~~Stage 1 only        & 53.3 & 47.9 & 42.8 \\
V2:~~Stage 1 + MMR       & 60.4 & 51.7 & 46.2 \\
V3:~~Stage 1 + Stage 2   & 59.2 & 48.5 & 46.0 \\
V4:~~Full AtFree         & \textbf{61.0} & \textbf{53.0} & \textbf{47.6} \\
\bottomrule
\end{tabular}
\caption{Component ablation in token F1. V1 uses Stage~1 only, V2 adds MMR, V3 removes policy-aware acquisition from Stage~2, and V4 is full \method. Shading marks Full Prompt. Bold marks the best V1--V4 result.}
\label{tab:ablation}
\end{table}

Table~\ref{tab:efficiency} provides a repeatability check for controlled latency measurements on HotpotQA and TriviaQA with Qwen3-8B. Across three passes, coefficients of variation remain below 2.1\% for both tasks. \method has the lowest mean TTFT in this analysis, averaging 0.766 s on HotpotQA and 0.466 s on TriviaQA. Preprocessing accounts for 32\% and 35\% of these totals, while shorter prompts reduce target-model TTFT to 0.517\,s and 0.304\,s. The reported LM latency for SnapKV and StreamingLLM remains at least 98\% of that with Full Prompt, whereas \method reduces end-to-end TTFT even after accounting for selection overhead.

\subsection{Ablation Study}
\label{sec:ablation}

\paragraph{Component-level ablation.}
Table~\ref{tab:ablation} compares four variants on HotpotQA, MultiFieldQA\_en, and Qasper across three target LLMs. Within each backbone--dataset setting, V1--V4 use the same fixed target budget, yielding a matched-budget component comparison. The \emph{Component-Ablation End-to-End TTFT} section of the appendix reports the corresponding end-to-end TTFT values. V1 uses the recall-oriented Stage~1 ranker alone. V2 applies span-level MMR~\citep{mmr}, where relevance is the aggregated Stage~1 score and redundancy is measured by signature-token Jaccard similarity. $\lambda=0.7$ was selected on the validation split and then fixed across datasets. V3 uses the learned Stage~2 ranker without the explicit acquisition terms, while V4 is the complete \method with the acquisition policy in Eq.~\eqref{eq:acquisition}. V2--V4 share the same Stage~1 survivors, span-candidate pool, shortlist caps, token budgets, and overlap constraints. V4 improves over V1 in all nine model--dataset pairs (+0.6--7.7 F1 points). MMR is a competitive alternative, improving over V1 in seven pairs. The Stage~2 ranker without the acquisition policy shows mixed results relative to MMR, whereas V4 improves over V3 in all nine pairs (+0.6--4.5 F1 points) with comparable end-to-end TTFT (see the appendix). V4 is the best variant in eight settings and is within 0.3 of the best result in the remaining setting.

\begin{table}[t]
\centering
\small
\setlength{\tabcolsep}{4pt}
\begin{tabular}{lcc}
\toprule
\textbf{Variant} & \textbf{F1} & \textbf{E2E TTFT (s)} \\
\midrule
No Stage~1 score prior       & 44.9 & 0.329 \\
No budget/cost signals       & 43.9 & 0.324 \\
No query-relevance signals   & 43.8 & 0.321 \\
No structural/reasoning signals & 41.4 & 0.311 \\
Budget/cost signals only     & 42.5 & 0.301 \\
Query-relevance signals only & 41.9 & 0.329 \\
\midrule
Full Stage~2 (all signals)   & \textbf{45.1} & 0.335 \\
\bottomrule
\end{tabular}
\caption{Stage~2 signal ablation on HotpotQA
(Llama-3.1-8B-Instruct, $b{=}0.1$). Bold marks the best F1.}
\label{tab:stage2_signal}
\end{table}

\paragraph{Stage~2 signal ablation.}
The results in Table~\ref{tab:stage2_signal} show that, on HotpotQA with Llama-3.1-8B-Instruct at $b=0.1$, removing structural and reasoning signals causes the largest F1 decrease, from 45.1 to 41.4. Removing query-relevance or budget-and-cost signals reduces F1 to 43.8 and 43.9, respectively, whereas removing the Stage~1 score prior has only a minor effect (44.9). Neither single-group variant matches the full model. End-to-end TTFT varies only from 0.301 to 0.335 s. On Qwen3-8B, removing bridge and reasoning-gap features and retraining Stage 2 at matched budgets reduces F1 by 5.3 and 4.9 points on HotpotQA and 2WikiMQA, respectively, compared with 3.6 on TriviaQA (see the appendix).

\subsection{Ranker Reuse and Feature Diagnostics}
\label{sec:generalization}

\begin{table}[t]
\centering
\small
\setlength{\tabcolsep}{2pt}

\begin{minipage}[t]{0.48\linewidth}
\centering
\textbf{Stage~1 — Chunk Ranker}\\[3pt]
\begin{tabular}{lc}
\toprule
Feature & \% \\
\midrule
Title / heading overlap   & 45.9 \\
IDF query term overlap    & 8.0  \\
Log chunk length          & 7.2  \\
High-info ratio           & 5.9  \\
TF-IDF query cosine       & 5.3  \\
Bridge score              & 5.2  \\
BM25 query score          & 5.0  \\
Query TF ratio            & 4.3  \\
Entity richness score     & 4.2  \\
Chargram prev cosine      & 3.1  \\
Query bigram overlap      & 3.0  \\
Chargram query cosine     & 2.9  \\
\bottomrule
\end{tabular}
\end{minipage}
\hfill
\begin{minipage}[t]{0.50\linewidth}
\centering
\textbf{Stage~2 — Span Ranker}\\[3pt]
\begin{tabular}{lc}
\toprule
Feature & \% \\
\midrule
Reasoning gap fill [R]    & 19.6 \\
Remaining budget [B]      & 18.0 \\
Entity connectivity [E]   & 15.7 \\
Selected token ratio [B]  & 14.9 \\
Signature novelty [S]     & 14.7 \\
Selected span ratio [B]   & 5.7  \\
Entity overlap (max) [E]  & 4.2  \\
Token cost [B]            & 3.1  \\
Fragmentation [S]         & 1.8  \\
Entity overlap (mean) [E] & 1.3  \\
Cost / budget [B]         & 0.6  \\
Gap to nearest [S]        & 0.3  \\
\bottomrule
\end{tabular}
\end{minipage}
\caption{Ranker feature importance. Stage 2 groups:
[R] reasoning, [B] budget/cost, [E] entity, and
[S] selection state.}
\label{tab:feature_importance}
\end{table}

We reuse the same rankers and acquisition weights across all three backbones in Table~\ref{tab:main_retrieval} without model-specific retraining or internal model signals, achieving TTFT speedups of 1.51--5.95$\times$. On 4-bit Qwen3-32B, \method meets the 95\% score-retention criterion on all six primary tasks and achieves higher TTFT speedups than BGE on five (see the appendix).

Table~\ref{tab:feature_importance} reports Stage~1 gain importance and Stage~2 permutation importance~\citep{modelreliance} using inference-time features only. Stage~1 is dominated by title/heading
overlap (45.9\%), consistent with recall-oriented structural filtering. Stage~2 distributes importance across reasoning-gap fill (19.6\%), remaining budget (18.0\%), entity connectivity (15.7\%), selected-token ratio (14.9\%), and signature novelty (14.7\%), reflecting its role in budget-aware evidence composition. The
pipeline records feature scores, candidate scores,
retained spans, and budget states at each selection step, enabling transparent and auditable inspection at both aggregate and instance levels. These importance values are descriptive rather than causal.
\FloatBarrier

\section{Conclusion and Limitations}

We presented \method, an attention-free input-side selector that combines recall-oriented filtering with set-conditioned span composition to remove low-utility context before target-model prefill. Under the shared 95\% score-retention sweep, \method is empirically feasible in all 17 backbone--dataset pairs and records the largest observed end-to-end TTFT speedup in 15. A disjoint Qwen3-8B calibration/evaluation split reproduces the same task-level pattern, while controlled ablations consistently support the complete composition policy. Cross-task results further suggest that achievable reduction depends on evidence locality, motivating future work on evidence-dispersion-aware routing.

\method is trained on four evidence-annotated datasets, and the strongest observed reductions occur on tasks with localized evidence. Broader evaluation is needed for domains with globally distributed evidence, heavier synthesis requirements, or different document structures. Moreover, held-out operating-point transfer and repeated-latency analyses currently cover six Qwen3-8B tasks and two datasets, respectively. Extending both protocols across backbones, datasets, and evidence regimes would provide a more comprehensive assessment of transfer and deployment robustness.

\bibliography{references}

@article{bm25,
  title   = {The Probabilistic Relevance Framework: {BM25} and Beyond},
  author  = {Robertson, Stephen E. and Zaragoza, Hugo},
  journal = {Foundations and Trends in Information Retrieval},
  volume  = {3},
  number  = {4},
  pages   = {333--389},
  year    = {2009},
  doi     = {10.1561/1500000019}
}

@misc{bge,
  title         = {{C-Pack}: Packaged Resources to Advance General Chinese Embedding},
  author        = {Xiao, Shitao and Liu, Zheng and Zhang, Peitian and Muennighoff, Niklas},
  year          = {2023},
  eprint        = {2309.07597},
  archivePrefix = {arXiv},
  primaryClass  = {cs.CL}
}

@inproceedings{rationales,
  title     = {Using ``Annotator Rationales'' to Improve Machine Learning for Text Categorization},
  author    = {Zaidan, Omar and Eisner, Jason and Piatko, Christine},
  booktitle = {Human Language Technologies 2007: The Conference of the North American Chapter of the Association for Computational Linguistics; Proceedings of the Main Conference},
  pages     = {260--267},
  year      = {2007},
  address   = {Rochester, New York},
  publisher = {Association for Computational Linguistics},
  url       = {https://aclanthology.org/N07-1033/}
}

@inproceedings{rationalizing,
  title     = {Rationalizing Neural Predictions},
  author    = {Lei, Tao and Barzilay, Regina and Jaakkola, Tommi},
  booktitle = {Proceedings of the 2016 Conference on Empirical Methods in Natural Language Processing},
  pages     = {107--117},
  year      = {2016},
  address   = {Austin, Texas},
  publisher = {Association for Computational Linguistics},
  doi       = {10.18653/v1/D16-1011},
  url       = {https://aclanthology.org/D16-1011/}
}

@inproceedings{bridgereasoning,
  title     = {Simple yet Effective Bridge Reasoning for Open-Domain Multi-Hop Question Answering},
  author    = {Xiong, Wenhan and Yu, Mo and Guo, Xiaoxiao and Wang, Hong and Chang, Shiyu and Campbell, Murray and Wang, William Yang},
  booktitle = {Proceedings of the 2nd Workshop on Machine Reading for Question Answering},
  pages     = {48--52},
  year      = {2019},
  address   = {Hong Kong, China},
  publisher = {Association for Computational Linguistics},
  doi       = {10.18653/v1/D19-5806},
  url       = {https://aclanthology.org/D19-5806/}
}

@inproceedings{recomp,
  title     = {{RECOMP}: Improving Retrieval-Augmented {LM}s with Context Compression and Selective Augmentation},
  author    = {Xu, Fangyuan and Shi, Weijia and Choi, Eunsol},
  booktitle = {The Twelfth International Conference on Learning Representations},
  year      = {2024},
  url       = {https://proceedings.iclr.cc/paper_files/paper/2024/hash/bda88ed2892f5e61c9a9bf215c566913-Abstract-Conference.html}
}

@inproceedings{cpc,
  title     = {Prompt Compression with Context-Aware Sentence Encoding for Fast and Improved {LLM} Inference},
  author    = {Liskavets, Barys and Ushakov, Maxim and Roy, Shuvendu and Klibanov, Mark and Etemad, Ali and Luke, Shane K.},
  booktitle = {Proceedings of the AAAI Conference on Artificial Intelligence},
  volume    = {39},
  number    = {23},
  pages     = {24595--24604},
  year      = {2025},
  doi       = {10.1609/aaai.v39i23.34639},
  url       = {https://ojs.aaai.org/index.php/AAAI/article/view/34639}
}

@inproceedings{h2o,
  title     = {{H2O}: Heavy-Hitter Oracle for Efficient Generative Inference of Large Language Models},
  author    = {Zhang, Zhenyu and Sheng, Ying and Zhou, Tianyi and Chen, Tianlong and Zheng, Lianmin and Cai, Ruisi and Song, Zhao and Tian, Yuandong and Re, Christopher and Barrett, Clark and Wang, Zhangyang and Chen, Beidi},
  booktitle = {Advances in Neural Information Processing Systems},
  year      = {2023}
}

@inproceedings{streamingllm,
  title     = {{StreamingLLM}: Efficient Streaming Language Models with Attention Sinks},
  author    = {Xiao, Guangxuan and Tian, Yuandong and Chen, Beidi and Han, Song and Lewis, Mike},
  booktitle = {International Conference on Learning Representations},
  year      = {2024}
}

@inproceedings{snapkv,
  title     = {{SnapKV}: {LLM} Knows What You Are Looking for before Generation},
  author    = {Li, Yuhong and Huang, Yingbing and Yang, Bowen and Venkitesh, Bharat and Locatelli, Andrea and Ye, Hanchen and Cai, Tianle and Lewis, Patrick and Chen, Deming},
  booktitle = {Advances in Neural Information Processing Systems},
  year      = {2024}
}

@inproceedings{quest,
  title     = {{Quest}: Query-Aware Sparsity for Efficient Long-Context {LLM} Inference},
  author    = {Tang, Jiaming and Zhao, Yilong and Zhu, Kan and Xiao, Guangxuan and Kasikci, Baris and Han, Song},
  booktitle = {Proceedings of the 41st International Conference on Machine Learning},
  year      = {2024}
}

@inproceedings{sliminfer,
  title     = {{SlimInfer}: Accelerating Long-Context {LLM} Inference via Dynamic Token Pruning},
  author    = {Long, Lingkun and Yang, Rubing and Huang, Yushi and Hui, Desheng and Zhou, Ao and Yang, Jianlei},
  booktitle = {Proceedings of the AAAI Conference on Artificial Intelligence},
  volume    = {40},
  number    = {38},
  pages     = {32284--32292},
  year      = {2026},
  doi       = {10.1609/aaai.v40i38.40502},
  url       = {https://ojs.aaai.org/index.php/AAAI/article/view/40502}
}

@inproceedings{selectivecontext,
  title     = {Compressing Context to Enhance Inference Efficiency of Large Language Models},
  author    = {Li, Yucheng and Dong, Bo and Lin, Chenghua and Guerin, Frank},
  booktitle = {Proceedings of the 2023 Conference on Empirical Methods in Natural Language Processing},
  year      = {2023}
}

@inproceedings{llmlingua,
  title     = {{LLMLingua}: Compressing Prompts for Accelerated Inference of Large Language Models},
  author    = {Jiang, Huiqiang and Wu, Qianhui and Lin, Chin-Yew and Yang, Yuqing and Qiu, Lili},
  booktitle = {Proceedings of the 2023 Conference on Empirical Methods in Natural Language Processing},
  pages     = {13358--13376},
  year      = {2023}
}

@inproceedings{longllmlingua,
  title     = {{LongLLMLingua}: Accelerating and Enhancing {LLM}s in Long Context Scenarios via Prompt Compression},
  author    = {Jiang, Huiqiang and Wu, Qianhui and Luo, Xufang and Li, Dongsheng and Lin, Chin-Yew and Yang, Yuqing and Qiu, Lili},
  booktitle = {Proceedings of the 62nd Annual Meeting of the Association for Computational Linguistics (Volume 1: Long Papers)},
  pages     = {1658--1677},
  year      = {2024},
  address   = {Bangkok, Thailand},
  publisher = {Association for Computational Linguistics},
  doi       = {10.18653/v1/2024.acl-long.91},
  url       = {https://aclanthology.org/2024.acl-long.91/}
}

@inproceedings{llmlingua2,
  title     = {{LLMLingua-2}: Data Distillation for Efficient and Faithful Task-Agnostic Prompt Compression},
  author    = {Pan, Zhuoshi and Wu, Qianhui and Jiang, Huiqiang and Xia, Menglin and Luo, Xufang and Zhang, Jue and Lin, Qingwei and R{\"u}hle, Victor and Yang, Yuqing and Lin, Chin-Yew and Zhao, H. Vicky and Qiu, Lili and Zhang, Dongmei},
  booktitle = {Findings of the Association for Computational Linguistics: ACL 2024},
  pages     = {963--981},
  year      = {2024},
  address   = {Bangkok, Thailand},
  publisher = {Association for Computational Linguistics},
  doi       = {10.18653/v1/2024.findings-acl.57},
  url       = {https://aclanthology.org/2024.findings-acl.57/}
}

@inproceedings{perceptioncompressor,
  title     = {Perception Compressor: A Training-Free Prompt Compression Framework in Long Context Scenarios},
  author    = {Tang, Jiwei and Xu, Jin and Lu, Tingwei and Zhang, Zhicheng and Zhao, Yiming and Hai, Lin and Zheng, Hai-Tao},
  booktitle = {Findings of the Association for Computational Linguistics: NAACL 2025},
  pages     = {4093--4108},
  year      = {2025},
  address   = {Albuquerque, New Mexico},
  publisher = {Association for Computational Linguistics},
  doi       = {10.18653/v1/2025.findings-naacl.229},
  url       = {https://aclanthology.org/2025.findings-naacl.229/}
}

@misc{icae,
  title         = {In-Context Autoencoder for Context Compression in a Large Language Model},
  author        = {Ge, Tao and Hu, Jing and Wang, Lei and Wang, Xun and Chen, Si-Qing and Wei, Furu},
  year          = {2023},
  eprint        = {2307.06945},
  archivePrefix = {arXiv}
}

@inproceedings{xrag,
  title     = {{xRAG}: Extreme Context Compression for Retrieval-Augmented Generation with One Token},
  author    = {Cheng, Xin and Wang, Xun and Zhang, Xingxing and Ge, Tao and Chen, Si-Qing and Wei, Furu and Zhang, Huishuai and Zhao, Dongyan},
  booktitle = {Advances in Neural Information Processing Systems},
  volume    = {37},
  year      = {2024},
  doi       = {10.52202/079017-3476},
  url       = {https://proceedings.neurips.cc/paper_files/paper/2024/hash/c5cf13bfd3762821ef7607e63ee90075-Abstract-Conference.html}
}

@misc{500xcompressor,
  title         = {{500xCompressor}: Generalized Prompt Compression for Large Language Models},
  author        = {Li, Zongqian and Huang, Yinhong and Jiang, Yixuan and Han, Qi and Hao, Jianye},
  year          = {2024},
  eprint        = {2408.03094},
  archivePrefix = {arXiv}
}

@inproceedings{ehpc,
  title     = {Efficient Prompt Compression with Evaluator Heads for Long-Context Transformer Inference},
  author    = {Fei, Weizhi and Niu, Xueyan and Xie, Guoqing and Liu, Yingqing and Bai, Bo and Han, Wei},
  booktitle = {Advances in Neural Information Processing Systems},
  volume    = {38},
  year      = {2025},
  url       = {https://papers.nips.cc/paper_files/paper/2025/hash/e356ed5f27885c79c7cb597bb1107c94-Abstract-Conference.html}
}

@inproceedings{lightgbm,
  title     = {{LightGBM}: A Highly Efficient Gradient Boosting Decision Tree},
  author    = {Ke, Guolin and Meng, Qi and Finley, Thomas and Wang, Taifeng and Chen, Wei and Ma, Weidong and Ye, Qiwei and Liu, Tie-Yan},
  booktitle = {Advances in Neural Information Processing Systems},
  year      = {2017}
}

@inproceedings{mmr,
  title     = {The Use of {MMR}, Diversity-Based Reranking for Reordering Documents and Producing Summaries},
  author    = {Carbonell, Jaime G. and Goldstein, Jade},
  booktitle = {Proceedings of the 21st Annual International ACM SIGIR Conference on Research and Development in Information Retrieval},
  pages     = {335--336},
  year      = {1998},
  publisher = {ACM},
  doi       = {10.1145/290941.291025}
}

@inproceedings{dfrag,
  title     = {{DF-RAG}: Query-Aware Diversity for Retrieval-Augmented Generation},
  author    = {Khan, Saadat Hasan and Hong, Spencer and Wu, Jingyu and Lybarger, Kevin and Yin, Youbing and Babinsky, Erin and Liu, Daben},
  booktitle = {Findings of the Association for Computational Linguistics: EACL 2026},
  pages     = {2873--2894},
  year      = {2026},
  publisher = {Association for Computational Linguistics},
  doi       = {10.18653/v1/2026.findings-eacl.150},
  url       = {https://aclanthology.org/2026.findings-eacl.150/}
}

@inproceedings{rag,
  title     = {Retrieval-Augmented Generation for Knowledge-Intensive {NLP} Tasks},
  author    = {Lewis, Patrick and Perez, Ethan and Piktus, Aleksandra and Petroni, Fabio and Karpukhin, Vladimir and Goyal, Naman and K{\"u}ttler, Heinrich and Lewis, Mike and Yih, Wen-tau and Rockt{\"a}schel, Tim and Riedel, Sebastian and Kiela, Douwe},
  booktitle = {Advances in Neural Information Processing Systems},
  volume    = {33},
  pages     = {9459--9474},
  year      = {2020},
  url       = {https://proceedings.neurips.cc/paper/2020/hash/6b493230205f780e1bc26945df7481e5-Abstract.html}
}

@inproceedings{dpr,
  title     = {Dense Passage Retrieval for Open-Domain Question Answering},
  author    = {Karpukhin, Vladimir and Oguz, Barlas and Min, Sewon and Lewis, Patrick and Wu, Ledell and Edunov, Sergey and Chen, Danqi and Yih, Wen-tau},
  booktitle = {Proceedings of the 2020 Conference on Empirical Methods in Natural Language Processing},
  pages     = {6769--6781},
  year      = {2020},
  address   = {Online},
  publisher = {Association for Computational Linguistics},
  doi       = {10.18653/v1/2020.emnlp-main.550},
  url       = {https://aclanthology.org/2020.emnlp-main.550/}
}

@inproceedings{fid,
  title     = {Leveraging Passage Retrieval with Generative Models for Open Domain Question Answering},
  author    = {Izacard, Gautier and Grave, Edouard},
  booktitle = {Proceedings of the 16th Conference of the European Chapter of the Association for Computational Linguistics: Main Volume},
  pages     = {874--880},
  year      = {2021},
  address   = {Online},
  publisher = {Association for Computational Linguistics},
  doi       = {10.18653/v1/2021.eacl-main.74},
  url       = {https://aclanthology.org/2021.eacl-main.74/}
}

@inproceedings{ircot,
  title     = {Interleaving Retrieval with Chain-of-Thought Reasoning for Knowledge-Intensive Multi-Step Questions},
  author    = {Trivedi, Harsh and Balasubramanian, Niranjan and Khot, Tushar and Sabharwal, Ashish},
  booktitle = {Proceedings of the 61st Annual Meeting of the Association for Computational Linguistics (Volume 1: Long Papers)},
  pages     = {10014--10037},
  year      = {2023},
  address   = {Toronto, Canada},
  publisher = {Association for Computational Linguistics},
  doi       = {10.18653/v1/2023.acl-long.557},
  url       = {https://aclanthology.org/2023.acl-long.557/}
}

@inproceedings{rankrag,
  title     = {{RankRAG}: Unifying Context Ranking with Retrieval-Augmented Generation in {LLM}s},
  author    = {Yu, Yue and Ping, Wei and Liu, Zihan and Wang, Boxin and You, Jiaxuan and Zhang, Chao and Shoeybi, Mohammad and Catanzaro, Bryan},
  booktitle = {Advances in Neural Information Processing Systems},
  volume    = {37},
  year      = {2024},
  doi       = {10.52202/079017-3850},
  url       = {https://proceedings.neurips.cc/paper_files/paper/2024/hash/db93ccb6cf392f352570dd5af0a223d3-Abstract.html}
}

@inproceedings{longbench,
  title     = {{LongBench}: A Bilingual, Multitask Benchmark for Long Context Understanding},
  author    = {Bai, Yushi and Lv, Xin and Zhang, Jiajie and Lyu, Hongchang and Tang, Jiankai and Huang, Zhidian and Du, Zhengxiao and Liu, Xiao and Zeng, Aohan and Hou, Lei and Dong, Yuxiao and Tang, Jie and Li, Juanzi},
  booktitle = {Proceedings of the 62nd Annual Meeting of the Association for Computational Linguistics (Volume 1: Long Papers)},
  pages     = {3119--3137},
  year      = {2024},
  address   = {Bangkok, Thailand},
  publisher = {Association for Computational Linguistics},
  doi       = {10.18653/v1/2024.acl-long.172},
  url       = {https://aclanthology.org/2024.acl-long.172/}
}

@article{qwen3,
  title   = {{Qwen3} Technical Report},
  author  = {Yang, An and Yu, Bowen and Hui, Binyuan and Zheng, Bo and Yu, Dayiheng and others},
  journal = {arXiv preprint arXiv:2505.09388},
  year    = {2025}
}

@article{llama3,
  title   = {The {Llama 3} Herd of Models},
  author  = {Grattafiori, Aaron and Dubey, Abhimanyu and Jauhri, Abhinav and Pandey, Abhinav and Kadian, Abhishek and others},
  journal = {arXiv preprint arXiv:2407.21783},
  year    = {2024}
}

@article{mistral,
  title   = {{Mistral 7B}},
  author  = {Jiang, Albert Q. and Sablayrolles, Alexandre and Mensch, Arthur and Bamford, Chris and Chaplot, Devendra Singh and others},
  journal = {arXiv preprint arXiv:2310.06825},
  year    = {2023}
}

@inproceedings{flashattention2,
  title     = {{FlashAttention-2}: Faster Attention with Better Parallelism and Work Partitioning},
  author    = {Dao, Tri},
  booktitle = {International Conference on Learning Representations},
  year      = {2024},
  url       = {https://openreview.net/forum?id=mZn2Xyh9Ec}
}

@article{modelreliance,
  title   = {All Models Are Wrong, but Many Are Useful: Learning a Variable's Importance by Studying an Entire Class of Prediction Models Simultaneously},
  author  = {Fisher, Aaron and Rudin, Cynthia and Dominici, Francesca},
  journal = {Journal of Machine Learning Research},
  volume  = {20},
  number  = {177},
  pages   = {1--81},
  year    = {2019},
  url     = {https://jmlr.org/papers/v20/18-760.html}
}

@inproceedings{provence,
  title     = {{Provence}: Efficient and Robust Context Pruning for Retrieval-Augmented Generation},
  author    = {Chirkova, Nadezhda and Formal, Thibault and Nikoulina, Vassilina and Clinchant, St{\'e}phane},
  booktitle = {International Conference on Learning Representations},
  year      = {2025},
  url       = {https://proceedings.iclr.cc/paper_files/paper/2025/hash/5e956fef0946dc1e39760f94b78045fe-Abstract-Conference.html}
}

@inproceedings{setr,
  title     = {Shifting from Ranking to Set Selection for Retrieval Augmented Generation},
  author    = {Lee, Dahyun and Jo, Yongrae and Park, Haeju and Lee, Moontae},
  booktitle = {Proceedings of the 63rd Annual Meeting of the Association for Computational Linguistics (Volume 1: Long Papers)},
  pages     = {17606--17619},
  year      = {2025},
  address   = {Vienna, Austria},
  publisher = {Association for Computational Linguistics},
  doi       = {10.18653/v1/2025.acl-long.861},
  url       = {https://aclanthology.org/2025.acl-long.861/}
}

@misc{sage,
  title         = {{SAGE}: Selective Attention-Guided Extraction for Token-Efficient Document Indexing},
  author        = {Wang, Xinzhi and Chen, Peter Baile and Vitagliano, Gerardo and Russo, Matthew and Chen, Jun and Cafarella, Michael J. and Madden, Samuel and Liu, Chunwei},
  year          = {2026},
  eprint        = {2604.15583},
  archivePrefix = {arXiv},
  doi           = {10.48550/arXiv.2604.15583},
  url           = {https://arxiv.org/abs/2604.15583}
}

@inproceedings{pop,
  title     = {{POP}: Prefill-Only Pruning for Efficient Large Model Inference},
  author    = {He, Junhui and Fu, Zhihui and Wang, Jun and Li, Qingan},
  booktitle = {Findings of the Association for Computational Linguistics: ACL 2026},
  pages     = {5864--5877},
  year      = {2026},
  address   = {San Diego, California, United States},
  publisher = {Association for Computational Linguistics},
  doi       = {10.18653/v1/2026.findings-acl.291},
  url       = {https://aclanthology.org/2026.findings-acl.291/}
}

@misc{vsprefill,
  title         = {{VSPrefill}: Vertical-Slash Sparse Attention with Lightweight Indexing for Long-Context Prefilling},
  author        = {Chen, Guanzhong},
  year          = {2026},
  eprint        = {2603.04460},
  archivePrefix = {arXiv},
  doi           = {10.48550/arXiv.2603.04460},
  url           = {https://arxiv.org/abs/2603.04460}
}

@inproceedings{dmgrag,
  title     = {{DMG-RAG}: Dynamic Multi-Grained Retrieval Augmented Generation for Multi-Hop QA},
  author    = {Pei, Yu and Maimaiti, Mieradilijiang and Chen, Yi and Le, Wu and Xie, Zhuofei and Chen, Jiawei},
  booktitle = {International Joint Conference on Neural Networks},
  year      = {2026},
  url       = {https://www.miradeljan.com/publication/2026_ijcnn_dmg_rag}
}

@inproceedings{duoattention,
  title={DuoAttention: Efficient Long-Context LLM Inference with Retrieval and Streaming Heads},
  author={Xiao, Guangxuan and Tang, Jiaming and Zuo, Jingwei and Guo, Junxian and Yang, Shang and Tang, Haotian and Fu, Yao and Han, Song},
  booktitle={International Conference on Learning Representations},
  year={2025}
}

@inproceedings{lserve,
  title={LServe: Efficient Long-sequence LLM Serving with Unified Sparse Attention},
  author={Yang, Shang and Guo, Junxian and Tang, Haotian and Hu, Qinghao and Xiao, Guangxuan and Tang, Jiaming and Lin, Yujun and Liu, Zhijian and Lu, Yao and Han, Song},
  booktitle={Proceedings of Machine Learning and Systems},
  volume={7},
  year={2025}
}

@inproceedings{cca,
  title={Core Context Aware Transformers for Long Context Language Modeling},
  author={Chen, Yaofo and You, Zeng and Zhang, Shuhai and Li, Haokun and Li, Yirui and Wang, Yaowei and Tan, Mingkui},
  booktitle={Proceedings of the 42nd International Conference on Machine Learning},
  volume={267},
  pages={9691--9710},
  year={2025},
  publisher={PMLR}
}

@inproceedings{lca,
  title={Latent-Condensed Transformer for Efficient Long Context Modeling},
  author={You, Zeng and Chen, Yaofo and Chen, Qiuwu and Sun, Ying and Zhang, Shuhai and Li, Yingjian and Wang, Yaowei and Tan, Mingkui},
  booktitle={Proceedings of the 64th Annual Meeting of the Association for Computational Linguistics (Volume 1: Long Papers)},
  pages={25656--25671},
  year={2026},
  publisher={Association for Computational Linguistics}
}

@inproceedings{ram,
  title={Read As Human: Compressing Context via Parallelizable Close Reading and Skimming},
  author={Tang, Jiwei and Liu, Shilei and Zhang, Zhicheng and Lv, Qingsong and Zhao, Runsong and Lu, Tingwei and Liu, Langming and Chen, Haibin and Yuan, Yujin and Zheng, Hai-Tao and Su, Wenbo and Zheng, Bo},
  booktitle={Proceedings of the 64th Annual Meeting of the Association for Computational Linguistics (Volume 1: Long Papers)},
  pages={28393--28406},
  year={2026},
  publisher={Association for Computational Linguistics}
}

@inproceedings{comi,
  title={COMI: Coarse-to-fine Context Compression via Marginal Information Gain},
  author={Tang, Jiwei and Liu, Shilei and Zhang, Zhicheng and Yuan, Yujin and Zheng, Libin and Su, Wenbo and Zheng, Bo},
  booktitle={International Conference on Learning Representations},
  year={2026}
}

@article{tac,
  title={Thinking as Compression: Your Reasoning Model is Secretly a Context Compressor},
  author={Ma, Guoxin and Liu, Yibing and Li, Chengzhengxu and Liang, Yu and Wang, Yan and Zhang, Yueyang and Chen, Kecheng and Zhang, Zhaohan and Sun, Zhiyuan and Shi, Daiting},
  journal={arXiv preprint arXiv:2605.28713},
  year={2026}
}

\clearpage
\section*{Appendix: Extended Technical Material}
\setcounter{dbltopnumber}{3}\renewcommand{\dbltopfraction}{0.95}\renewcommand{\dblfloatpagefraction}{0.65}\renewcommand{\textfraction}{0.05}

\setcounter{secnumdepth}{2}
\setcounter{section}{0}
\setcounter{subsection}{0}
\setcounter{table}{0}
\setcounter{figure}{0}
\setcounter{equation}{0}
\renewcommand{\thesection}{S\arabic{section}}
\renewcommand{\thesubsection}{\thesection.\arabic{subsection}}
\renewcommand{\thetable}{S\arabic{table}}
\renewcommand{\thefigure}{S\arabic{figure}}
\renewcommand{\theequation}{S\arabic{equation}}

\section{Held-Out Operating-Point Evaluation}
\label{app:heldout_protocol}

We conduct a held-out evaluation on the six Qwen3-8B primary tasks.
Each dataset is partitioned by example into fixed 20\% calibration and
80\% evaluation subsets using the deterministic split identifier
\texttt{atfree-longbench-20-80-v1}. The partition is shared across all
methods and does not affect selector training.

For each method--dataset pair, we select the most aggressive evaluated
operating point satisfying
$\mathrm{Score\text{-}Ret} \geq 95$ on the calibration subset and apply
it unchanged to the evaluation subset. When no evaluated point reaches
the threshold, we select the point with the highest calibration Score-Ret,
breaking ties in favor of the more aggressive setting. The corresponding
evaluation cell is left unshaded in Table~\ref{tab:protocol_eval80}. Score
retention on each subset is computed relative to Full Prompt on the same
subset. The learned rankers, acquisition weights,
and dataset-level configurations remain fixed throughout this
evaluation.

\paragraph{Selection rule.}
For method $a$, dataset $d$, split $z\in\{\mathrm{cal},\mathrm{eval}\}$,
and an evaluated budget $b\in\mathcal{B}$, we define score retention as
\begin{equation}
R_{a,d,z}(b)=100\,\frac{\mathrm{Score}_{a,d,z}(b)}
{\mathrm{Score}_{\mathrm{Full},d,z}}.
\label{eq:heldout_retention}
\end{equation}
The calibration operating point is the smallest feasible budget,
\begin{equation}
b^*_{a,d}=\min\bigl\{b\in\mathcal{B}:R_{a,d,\mathrm{cal}}(b)\geq95\bigr\},
\label{eq:heldout_budget_selection}
\end{equation}
where a smaller $b$ is more aggressive. If the feasible set is empty, we use
$b^*_{a,d}=\arg\max_{b\in\mathcal{B}}R_{a,d,\mathrm{cal}}(b)$ and break ties
by choosing the smaller budget. We then evaluate $R_{a,d,\mathrm{eval}}(b^*_{a,d})$
on the disjoint split without changing any parameter. Table~\ref{tab:protocol_eval80}
shades precisely those transferred cells for which this evaluation retention
remains at least 95\%.

\paragraph{Purpose of the held-out study.}
The held-out protocol complements rather than replaces the primary
quality-constrained sweep. The primary evaluation asks how much end-to-end
latency reduction each method can achieve while satisfying a common quality
criterion on the complete task split. The held-out study instead asks whether
an operating point selected from one subset remains feasible on disjoint
examples. It therefore measures budget transferability rather than the
quality--efficiency frontier itself. This distinction matters because a
budget can appear feasible on calibration examples yet fail when evidence
density, answer type, or document structure changes across examples.

\paragraph{Interpretation.}
A transferred operating point is successful only when it preserves at least
95\% of the matched Full Prompt score on the disjoint evaluation subset. The
target model, prompt template, selector parameters, acquisition weights, and
dataset-level candidate rules remain unchanged after calibration. Thus,
calibration--evaluation differences reflect example-level variation rather
than further tuning. We report both feasibility and end-to-end TTFT because a
conservative transferred budget can preserve quality while providing limited
practical latency reduction.

\begin{table*}[t]
  \centering
  \setlength{\tabcolsep}{2.2pt}
  \fontsize{8.5}{10}\selectfont

  \begin{tabular*}{\textwidth}{@{\extracolsep{\fill}}ll rr rr rr rr rr rr@{}}
  \toprule
  & & \multicolumn{2}{c}{\textbf{HotpotQA}$^\ddagger$}
    & \multicolumn{2}{c}{\textbf{MuSiQue}$^\ddagger$}
    & \multicolumn{2}{c}{\textbf{MultiFieldQA\_en}}
    & \multicolumn{2}{c}{\textbf{TriviaQA}}
    & \multicolumn{2}{c}{\textbf{2WikiMQA}$^\ddagger$}
    & \multicolumn{2}{c}{\textbf{SAMSum}} \\
  \cmidrule(lr){3-4}\cmidrule(lr){5-6}\cmidrule(lr){7-8}
  \cmidrule(lr){9-10}\cmidrule(lr){11-12}\cmidrule(lr){13-14}
  & \textbf{Method}
    & TTFT-S & F1  & TTFT-S & F1  & TTFT-S & F1
    & TTFT-S & F1  & TTFT-S & F1  & TTFT-S & R-L \\
  \midrule
  \multirow{7}{*}{\rotatebox[origin=c]{90}{\textbf{Qwen3-8B}}}
  & Full Prompt
    & 1.00$\times$ & \cellcolor{gray!15}58.9
    & 1.00$\times$ & \cellcolor{gray!15}35.4
    & 1.00$\times$ & \cellcolor{gray!15}52.7
    & 1.00$\times$ & \cellcolor{gray!15}87.8
    & 1.00$\times$ & \cellcolor{gray!15}45.6
    & 1.00$\times$ & \cellcolor{gray!15}36.6 \\
  & BGE
    & 2.22$\times$ & \cellcolor{gray!15}56.5
    & \textbf{2.75}$\times$ & \cellcolor{gray!15}38.8
    & 2.12$\times$ & 48.7
    & 2.04$\times$ & \cellcolor{gray!15}85.7
    & 2.02$\times$ & \cellcolor{gray!15}46.1
    & 1.79$\times$ & \cellcolor{gray!15}35.9 \\
  & LLMLingua-2
    & 1.26$\times$ & 54.9
    & 1.02$\times$ & \cellcolor{gray!15}35.9
    & 1.21$\times$ & 47.3
    & 2.53$\times$ & \cellcolor{gray!15}85.8
    & 1.35$\times$ & 40.2
    & 1.06$\times$ & \cellcolor{gray!15}35.1 \\
  & LongLLMLingua
    & 0.51$\times$ & \cellcolor{gray!15}56.1
    & 0.51$\times$ & 32.2
    & 0.50$\times$ & 46.0
    & 0.90$\times$ & \cellcolor{gray!15}86.1
    & 0.51$\times$ & \cellcolor{gray!15}43.6
    & 0.47$\times$ & \cellcolor{gray!15}35.9 \\
  & SnapKV
    & 1.02$\times$ & \cellcolor{gray!15}58.5
    & 1.02$\times$ & \cellcolor{gray!15}36.1
    & 1.01$\times$ & \cellcolor{gray!15}51.7
    & 1.02$\times$ & \cellcolor{gray!15}87.5
    & 1.02$\times$ & \cellcolor{gray!15}45.0
    & 1.01$\times$ & \cellcolor{gray!15}37.5 \\
  & StreamingLLM
    & 1.09$\times$ & \cellcolor{gray!15}56.9
    & 1.08$\times$ & 24.2
    & 1.13$\times$ & 49.7
    & 1.09$\times$ & \cellcolor{gray!15}86.2
    & 1.14$\times$ & \cellcolor{gray!15}45.1
    & 1.10$\times$ & 34.5 \\
  & \textbf{AtFree (Ours)}
    & \textbf{3.18}$\times$ & \cellcolor{gray!15}57.2
    & 2.04$\times$          & \cellcolor{gray!15}35.0
    & \textbf{2.15}$\times$ & \cellcolor{gray!15}51.3
    & \textbf{3.70}$\times$ & \cellcolor{gray!15}86.8
    & \textbf{2.13}$\times$ & \cellcolor{gray!15}45.5
    & \textbf{2.33}$\times$ & \cellcolor{gray!15}34.9 \\
  \bottomrule
  \end{tabular*}
  \caption{Held-out operating-point evaluation on Qwen3-8B.
  Operating points are selected on a fixed 20\% calibration subset and
  applied unchanged to the disjoint 80\% evaluation subset. TTFT-S
  denotes end-to-end speedup over Full Prompt. Shading marks feasibility
  under $\mathrm{Score\text{-}Ret} \geq 95$, while bold TTFT-S values mark the
  fastest feasible compressed method. $\ddagger$~In-domain
  selector-training dataset.}
  \label{tab:protocol_eval80}
\end{table*}

As shown in Table~\ref{tab:protocol_eval80}, \method remains feasible
on all six held-out tasks and achieves the largest feasible TTFT
speedup on five. BGE achieves a larger feasible speedup on MuSiQue,
while the primary comparison in Table~1 of the main paper also includes additional baselines.

Table~\ref{tab:eval20_complete_sweep} reports the complete 20\% calibration sweeps used to select the operating points transferred to Table~\ref{tab:protocol_eval80}.

\begin{table*}[t]
\centering
\scriptsize
\setlength{\tabcolsep}{2.2pt}
\resizebox{\textwidth}{!}{%
\begin{tabular}{llrrrrrrrrrr}
\toprule
\textbf{Dataset} & \textbf{Method} & \textbf{Full} & \multicolumn{9}{c}{\textbf{Calibration budget }$b$} \\
\cmidrule(lr){4-12}
& & & 0.1 & 0.2 & 0.3 & 0.4 & 0.5 & 0.6 & 0.7 & 0.8 & 0.9 \\
\midrule
HotpotQA & BGE & 67.3 & 62.1 & \cellcolor{gray!15}68.4 & \cellcolor{gray!15}66.5 & \cellcolor{gray!15}68.1 & \cellcolor{gray!15}68.8 & \cellcolor{gray!15}71.3 & \cellcolor{gray!15}71.5 & \cellcolor{gray!15}68.9 & \cellcolor{gray!15}70.7 \\
 & LLMLingua-2 & 67.3 & 48.2 & 60.6 & 58.9 & \cellcolor{gray!15}67.0 & \cellcolor{gray!15}64.7 & \cellcolor{gray!15}64.7 & \cellcolor{gray!15}68.9 & \cellcolor{gray!15}68.8 & \cellcolor{gray!15}68.1 \\
 & LongLLMLingua & 67.3 & 28.8 & 37.8 & 39.4 & 52.7 & 50.6 & \cellcolor{gray!15}65.3 & 58.5 & 63.7 & \cellcolor{gray!15}64.3 \\
 & SnapKV & 67.3 & \cellcolor{gray!15}67.2 & \cellcolor{gray!15}67.2 & \cellcolor{gray!15}67.3 & \cellcolor{gray!15}67.3 & \cellcolor{gray!15}67.2 & \cellcolor{gray!15}67.2 & \cellcolor{gray!15}67.2 & \cellcolor{gray!15}67.2 & \cellcolor{gray!15}67.3 \\
 & StreamingLLM & 67.3 & 57.9 & 60.1 & 63.7 & \cellcolor{gray!15}67.2 & \cellcolor{gray!15}65.6 & \cellcolor{gray!15}64.8 & \cellcolor{gray!15}64.8 & \cellcolor{gray!15}66.5 & \cellcolor{gray!15}64.0 \\
 & \textbf{AtFree} & 67.3 & 51.9 & \cellcolor{gray!15}65.5 & \cellcolor{gray!15}66.2 & \cellcolor{gray!15}67.9 & \cellcolor{gray!15}67.9 & \cellcolor{gray!15}67.9 & \cellcolor{gray!15}67.9 & \cellcolor{gray!15}67.9 & \cellcolor{gray!15}67.9 \\
\midrule
MuSiQue & BGE & 34.5 & \cellcolor{gray!15}32.8 & 30.1 & \cellcolor{gray!15}35.2 & 29.3 & \cellcolor{gray!15}34.1 & \cellcolor{gray!15}38.8 & \cellcolor{gray!15}38.2 & \cellcolor{gray!15}35.6 & 31.5 \\
 & LLMLingua-2 & 34.5 & 8.0 & 20.8 & \cellcolor{gray!15}36.0 & 31.2 & 26.0 & 27.9 & 32.5 & \cellcolor{gray!15}36.6 & \cellcolor{gray!15}36.1 \\
 & LongLLMLingua & 34.5 & 7.8 & 17.6 & 13.5 & 19.5 & 25.1 & 31.2 & \cellcolor{gray!15}33.5 & 30.9 & \cellcolor{gray!15}33.3 \\
 & SnapKV & 34.5 & 30.1 & \cellcolor{gray!15}33.6 & \cellcolor{gray!15}33.9 & \cellcolor{gray!15}34.0 & \cellcolor{gray!15}34.2 & \cellcolor{gray!15}34.5 & \cellcolor{gray!15}34.5 & \cellcolor{gray!15}34.5 & \cellcolor{gray!15}34.5 \\
 & StreamingLLM & 34.5 & 25.2 & 22.7 & 23.5 & 26.4 & 31.4 & 30.5 & 30.4 & 31.1 & 30.0 \\
 & \textbf{AtFree} & 34.5 & 23.7 & 26.9 & 30.1 & 32.3 & \cellcolor{gray!15}36.8 & 32.0 & \cellcolor{gray!15}39.0 & \cellcolor{gray!15}39.0 & \cellcolor{gray!15}39.0 \\
\midrule
MultiFieldQA\_en & BGE & 63.9 & 59.6 & 54.5 & \cellcolor{gray!15}67.5 & \cellcolor{gray!15}63.4 & \cellcolor{gray!15}64.9 & \cellcolor{gray!15}66.5 & \cellcolor{gray!15}68.7 & \cellcolor{gray!15}68.4 & \cellcolor{gray!15}63.9 \\
 & LLMLingua-2 & 63.9 & 20.7 & 43.1 & 51.5 & 57.2 & 60.4 & \cellcolor{gray!15}65.1 & \cellcolor{gray!15}68.4 & \cellcolor{gray!15}65.6 & \cellcolor{gray!15}65.8 \\
 & LongLLMLingua & 63.9 & 22.6 & 27.2 & 31.6 & 33.5 & 36.6 & 46.7 & 48.2 & 55.3 & 59.5 \\
 & SnapKV & 63.9 & \cellcolor{gray!15}62.8 & \cellcolor{gray!15}63.8 & \cellcolor{gray!15}63.8 & \cellcolor{gray!15}64.7 & \cellcolor{gray!15}64.0 & \cellcolor{gray!15}64.0 & \cellcolor{gray!15}63.8 & \cellcolor{gray!15}63.8 & \cellcolor{gray!15}64.6 \\
 & StreamingLLM & 63.9 & 37.6 & 40.3 & 46.9 & 51.1 & 52.9 & 51.9 & 52.3 & 54.5 & 56.2 \\
 & \textbf{AtFree} & 63.9 & 54.7 & 56.7 & \cellcolor{gray!15}65.9 & \cellcolor{gray!15}64.8 & \cellcolor{gray!15}65.3 & \cellcolor{gray!15}69.1 & \cellcolor{gray!15}69.9 & \cellcolor{gray!15}68.9 & \cellcolor{gray!15}65.9 \\
\bottomrule
\end{tabular}%
}
\caption{Complete operating-point sweeps on the fixed 20\% calibration subset with Qwen3-8B. Each row reports a method at all available normalized budgets $b$. Full is the uncompressed reference for the corresponding dataset. Shading marks $\mathrm{Score\text{-}Ret}\geq95\%$ relative to Full. Scores are token F1 for QA tasks and ROUGE-L for SAMSum. The symbol ``--'' denotes an unavailable or unevaluated setting. These sweeps determine the operating points transferred to the disjoint 80\% evaluation subset in Table~\ref{tab:protocol_eval80}.}
\label{tab:eval20_complete_sweep}
\end{table*}

\begin{table*}[t]
\centering
\scriptsize
\setlength{\tabcolsep}{2.2pt}
\resizebox{\textwidth}{!}{%
\begin{tabular}{llrrrrrrrrrr}
\toprule
\multicolumn{12}{c}{\textbf{Table~\ref{tab:eval20_complete_sweep} (continued)}} \\
\midrule
\textbf{Dataset} & \textbf{Method} & \textbf{Full} & \multicolumn{9}{c}{\textbf{Calibration budget }$b$} \\
\cmidrule(lr){4-12}
& & & 0.1 & 0.2 & 0.3 & 0.4 & 0.5 & 0.6 & 0.7 & 0.8 & 0.9 \\
\midrule
TriviaQA & BGE & 89.2 & 84.2 & \cellcolor{gray!15}86.7 & \cellcolor{gray!15}86.7 & \cellcolor{gray!15}86.7 & \cellcolor{gray!15}86.7 & \cellcolor{gray!15}86.7 & \cellcolor{gray!15}86.7 & \cellcolor{gray!15}86.7 & \cellcolor{gray!15}86.7 \\
 & LLMLingua-2 & 89.2 & \cellcolor{gray!15}90.8 & \cellcolor{gray!15}86.7 & \cellcolor{gray!15}89.2 & \cellcolor{gray!15}89.2 & \cellcolor{gray!15}89.2 & \cellcolor{gray!15}89.2 & \cellcolor{gray!15}86.7 & \cellcolor{gray!15}89.2 & \cellcolor{gray!15}89.2 \\
 & LongLLMLingua & 89.2 & \cellcolor{gray!15}89.2 & \cellcolor{gray!15}86.7 & \cellcolor{gray!15}91.7 & \cellcolor{gray!15}89.2 & \cellcolor{gray!15}89.2 & \cellcolor{gray!15}89.2 & \cellcolor{gray!15}89.2 & \cellcolor{gray!15}89.2 & \cellcolor{gray!15}89.2 \\
 & SnapKV & 89.2 & \cellcolor{gray!15}89.2 & \cellcolor{gray!15}89.2 & \cellcolor{gray!15}89.2 & \cellcolor{gray!15}89.2 & \cellcolor{gray!15}89.2 & \cellcolor{gray!15}89.2 & \cellcolor{gray!15}89.2 & \cellcolor{gray!15}89.2 & \cellcolor{gray!15}89.2 \\
 & StreamingLLM & 89.2 & \cellcolor{gray!15}86.7 & \cellcolor{gray!15}89.2 & \cellcolor{gray!15}89.2 & \cellcolor{gray!15}89.2 & \cellcolor{gray!15}89.2 & \cellcolor{gray!15}89.2 & \cellcolor{gray!15}89.2 & \cellcolor{gray!15}89.2 & \cellcolor{gray!15}89.2 \\
 & \textbf{AtFree} & 89.2 & \cellcolor{gray!15}86.7 & 84.2 & 84.2 & \cellcolor{gray!15}87.5 & \cellcolor{gray!15}87.5 & \cellcolor{gray!15}87.5 & \cellcolor{gray!15}85.0 & \cellcolor{gray!15}85.0 & \cellcolor{gray!15}85.0 \\
\midrule
2WikiMQA & BGE & 44.9 & 39.6 & \cellcolor{gray!15}48.1 & \cellcolor{gray!15}47.7 & \cellcolor{gray!15}50.3 & \cellcolor{gray!15}51.3 & \cellcolor{gray!15}45.8 & 40.5 & 41.5 & 39.0 \\
 & LLMLingua-2 & 44.9 & 27.1 & 28.2 & 31.0 & \cellcolor{gray!15}43.7 & \cellcolor{gray!15}49.7 & \cellcolor{gray!15}49.0 & \cellcolor{gray!15}45.0 & \cellcolor{gray!15}43.5 & \cellcolor{gray!15}44.9 \\
 & LongLLMLingua & 44.9 & 25.0 & 23.0 & 25.3 & 25.4 & 29.9 & 31.9 & 38.4 & 37.4 & \cellcolor{gray!15}44.0 \\
 & SnapKV & 44.9 & \cellcolor{gray!15}45.3 & \cellcolor{gray!15}44.9 & \cellcolor{gray!15}46.1 & \cellcolor{gray!15}46.1 & \cellcolor{gray!15}44.9 & \cellcolor{gray!15}44.9 & \cellcolor{gray!15}44.9 & \cellcolor{gray!15}44.9 & \cellcolor{gray!15}44.9 \\
 & StreamingLLM & 44.9 & 31.6 & 31.3 & 33.8 & 37.6 & 37.6 & 39.0 & 39.0 & 39.9 & 42.4 \\
 & \textbf{AtFree} & 44.9 & 31.1 & 40.1 & \cellcolor{gray!15}48.8 & \cellcolor{gray!15}44.6 & 40.4 & \cellcolor{gray!15}44.2 & \cellcolor{gray!15}44.4 & \cellcolor{gray!15}44.4 & \cellcolor{gray!15}44.4 \\
\midrule
SAMSum & BGE & 36.1 & 33.9 & 32.6 & \cellcolor{gray!15}35.2 & 33.1 & \cellcolor{gray!15}34.3 & 34.3 & \cellcolor{gray!15}34.7 & 34.2 & \cellcolor{gray!15}36.2 \\
 & LLMLingua-2 & 36.1 & 29.9 & 29.7 & 30.6 & 30.2 & 31.0 & 30.9 & 32.4 & \cellcolor{gray!15}34.4 & 33.2 \\
 & LongLLMLingua & 36.1 & 31.6 & 31.1 & 31.3 & 31.5 & 33.5 & 30.8 & 31.0 & 32.2 & 33.0 \\
 & SnapKV & 36.1 & \cellcolor{gray!15}36.9 & \cellcolor{gray!15}37.0 & \cellcolor{gray!15}37.4 & \cellcolor{gray!15}37.0 & \cellcolor{gray!15}36.1 & \cellcolor{gray!15}36.4 & \cellcolor{gray!15}36.5 & \cellcolor{gray!15}36.5 & \cellcolor{gray!15}36.3 \\
 & StreamingLLM & 36.1 & 33.4 & 33.9 & 34.3 & \cellcolor{gray!15}34.8 & \cellcolor{gray!15}35.3 & \cellcolor{gray!15}35.0 & \cellcolor{gray!15}35.6 & \cellcolor{gray!15}35.4 & \cellcolor{gray!15}36.0 \\
 & \textbf{AtFree} & 36.1 & 31.7 & 33.2 & \cellcolor{gray!15}35.0 & \cellcolor{gray!15}34.7 & \cellcolor{gray!15}34.7 & \cellcolor{gray!15}34.7 & \cellcolor{gray!15}34.7 & \cellcolor{gray!15}34.7 & \cellcolor{gray!15}34.7 \\
\bottomrule
\end{tabular}%
}
\end{table*}

\section{Evidence Structure by Dataset}
\label{app:evidence_structure}

Table~\ref{tab:evidence_structure_by_dataset} reports the evidence-structure statistics underlying the main-paper analysis, using the dataset-balanced ranker splits. A direct gold-evidence chunk has a passage-level alignment to the annotated supporting evidence. Local spans are maximal runs of such chunks with consecutive \texttt{order\_idx} values. Evidence is sparse in every dataset, and multi-hop datasets show particularly frequent separation across local spans. Qasper has fewer separated spans but much sparser direct evidence because its documents contain substantially more semantic chunks.

\paragraph{Evidence density, fragmentation, and locality.}
We characterize evidence structure along three related but distinct
dimensions. Evidence density is the fraction of semantic chunks directly
aligned with annotated supporting evidence. Fragmentation is the number of
maximal local evidence spans formed by those chunks. Locality describes the
length and positional concentration of each span. A context can therefore be
long but locally supported, short but highly fragmented, or both long and
sparse. These regimes impose different requirements on a context selector.
For an example with $n$ semantic chunks and direct gold-chunk set $G$,
evidence density is
\begin{equation}
D_{\mathrm{gold}}=\frac{|G|}{n}.
\label{eq:evidence_density}
\end{equation}
After sorting the indices in $G$, a new local span begins whenever two
consecutive gold chunks are non-adjacent. The number of resulting maximal
runs is the span count reported in Table~\ref{tab:evidence_structure_by_dataset}.

\paragraph{Alignment and scope.}
Gold supporting facts, passages, or paragraphs are mapped to the
sentence-aligned semantic chunks used by Stage~1. A chunk is direct gold
evidence when its text or source span overlaps an annotated support unit. An
annotation crossing a chunk boundary marks every overlapping chunk. These
statistics thus measure the context that must remain available to preserve
all directly annotated support, rather than the minimum number of sentences
needed by a particular target model. They count direct annotations only:
bridge chunks that introduce an entity or relation connecting two annotated
facts may be unlabeled. The reported density is consequently a conservative
lower bound on useful context, motivating Stage~1 auxiliary relevance grades
and Stage~2 set-conditioned composition.

\paragraph{Dataset-balanced aggregation.}
The aggregate row provides equalized coverage over the four selector-training
datasets rather than allowing the largest original dataset to dominate the
statistics. Every row uses the same chunking and evidence-alignment pipeline.
Reporting datasets separately is essential because a global average would
conceal the distinct regimes of multi-hop Wikipedia QA and long scientific
documents.

The high multi-span frequency (81.4\% overall and 92.9\% for MuSiQue) and low
median span length (consistently 1 chunk) motivate a two-stage design rather
than a single ranking pass. A per-chunk ranker cannot directly model the
joint utility of separated evidence spans, whereas enumerating all span
subsets is combinatorially expensive. Stage~1 consequently provides
high-recall chunk filtering, and Stage~2 evaluates local span candidates
with set-conditioned features under budget and overlap constraints.

\begin{table*}[t]
\centering
\small
\setlength{\tabcolsep}{5.5pt}
\begin{tabular}{lrrrrrrr}
\toprule
\textbf{Dataset} & \textbf{Examples} & \textbf{Chunks / ex.} & \textbf{Gold / ex.} & \textbf{Gold (\%)} & \textbf{Spans / ex.} & \textbf{Multi-span (\%)} & \textbf{Median span} \\
\midrule
HotpotQA & 13{,}000 & 10.00 & 2.00 & 20.0 & 1.80 & 79.8 & 1 \\
2WikiMQA & 12{,}000 & 10.16 & 2.53 & 24.9 & 2.00 & 82.9 & 1 \\
MuSiQue & 12{,}000 & 20.03 & 2.46 & 12.3 & 2.25 & 92.9 & 1 \\
Qasper & 2{,}408 & 51.52 & 1.78 & 3.5 & 1.28 & 25.3 & 1 \\
\midrule
\textbf{All} & \textbf{39{,}408} & \textbf{15.64} & \textbf{2.29} & \textbf{14.6} & \textbf{1.96} & \textbf{81.4} & \textbf{1} \\
\bottomrule
\end{tabular}
\caption{Evidence structure in the dataset-balanced ranker splits. ``Gold'' denotes directly aligned gold-evidence semantic chunks. A multi-span example contains more than one disjoint local span of directly aligned gold-evidence chunks.}
\label{tab:evidence_structure_by_dataset}
\end{table*}

\paragraph{Dataset-level regimes.}
The four datasets exhibit two recurring regimes. HotpotQA, 2WikiMQA, and
MuSiQue contain roughly two short evidence spans per example, so their primary
challenge is preserving complementary support distributed across the context.
MuSiQue shows the strongest fragmentation: 92.9\% of examples contain multiple
gold spans. Qasper has fewer disjoint spans but only 3.5\% directly aligned
gold chunks among substantially longer documents, making evidence sparsity its
dominant challenge. These differences explain why raw context length alone is
an incomplete predictor of compressibility: a long document with one localized
evidence region can tolerate aggressive reduction, whereas a shorter multi-hop
example can require several separated spans. AtFree addresses both cases by
separating high-recall filtering from budgeted span composition.

\section{Aggregated Quality--Efficiency Pareto Analysis}
\label{app:aggregate_pareto}

\begin{figure*}[t]
\centering
\includegraphics[width=\textwidth]{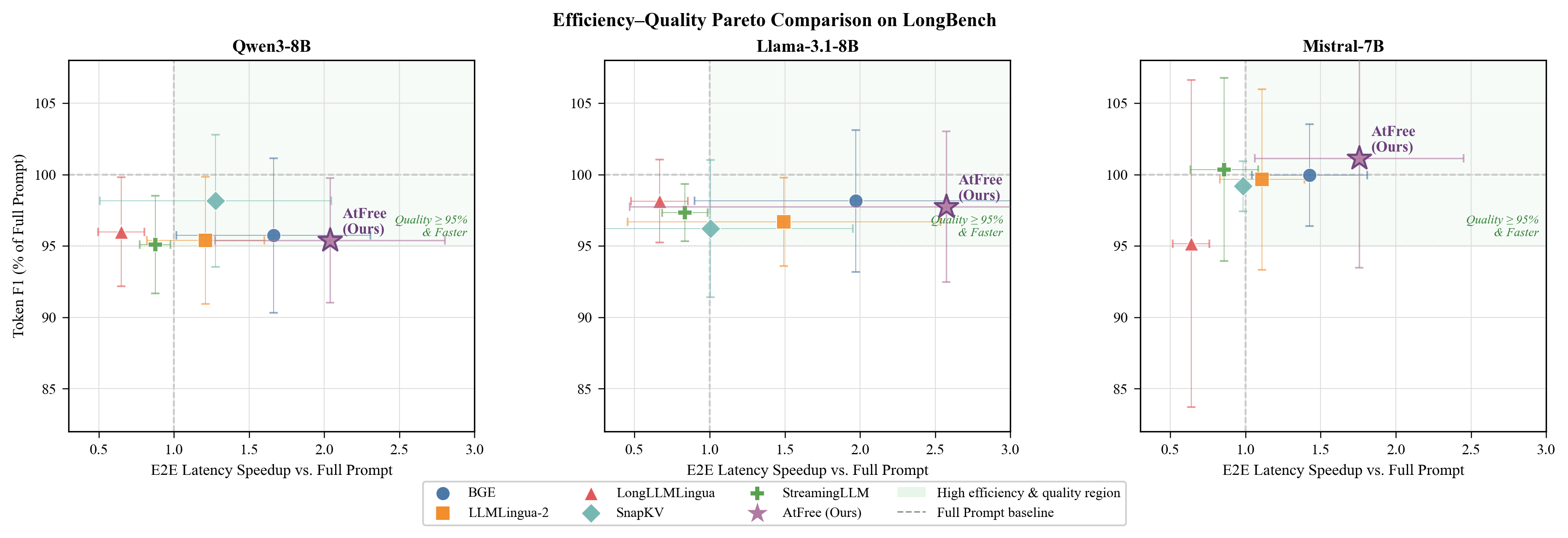}
\caption{Aggregated quality--efficiency comparison for AtFree and five representative baselines across three target LLMs. Markers and error bars denote the across-task arithmetic mean and standard deviation, respectively. The shaded region indicates relative quality of at least 95\% and speedup of at least $1\times$.}
\label{fig:aggregate_pareto}
\end{figure*}

Figure~\ref{fig:aggregate_pareto} summarizes the quality--efficiency trade-offs of \method and five representative baselines (BGE, LLMLingua-2, LongLLMLingua, SnapKV, and StreamingLLM) across three target LLMs. The comparison uses reported operating points rather than re-tuning methods for the plot. For each method $a$, backbone $m$, and task $d$, quality and latency are normalized against the matched Full Prompt run:
\begin{equation}
\begin{aligned}
q_{a,m,d}&=100\,\frac{\mathrm{Score}_{a,m,d}}{\mathrm{Score}_{\mathrm{Full},m,d}},\\
s_{a,m,d}&=\frac{L_{\mathrm{Full},m,d}}{L_{a,m,d}},
\end{aligned}
\label{eq:pareto_normalization}
\end{equation}
where $L$ denotes the end-to-end latency measure used for the comparison. Markers represent arithmetic means over available task cells, and error bars indicate across-task standard deviations. The reference lines mark Full Prompt quality ($q=100$) and no speedup ($s=1$); the shaded region indicates the joint quality and efficiency criterion. These aggregates are descriptive and do not establish statistical significance or per-task feasibility.

Across the three backbones, \method exhibits the largest mean speedup among the displayed methods while maintaining mean relative quality above 95\%. The error bars highlight variation across tasks, motivating the task-specific operating-point results reported elsewhere. Provence and RECOMP are not included in this visualization; their results are reported in the main paper.

\section{Scope Results on Additional LongBench Tasks}
\label{app:scope}

Table~\ref{tab:main_global} reports additional scope results on NarrativeQA, QMSum, Qasper, and MultiNews using the same quality-constrained sequential search as the primary table. Qasper is included in selector training (marked~$^\ddagger$), while the remaining datasets are evaluation-only. QMSum and Qasper remain feasible across the evaluated backbones, whereas NarrativeQA and MultiNews show more model-dependent feasibility, illustrating variation across evidence regimes rather than a change in the evaluation rule.

\paragraph{Choice and role of scope tasks.}
The four scope datasets cover evidence regimes that differ from the six
primary tasks. NarrativeQA requires narrative-scale integration. QMSum
requires meeting summarization. Qasper contains long scientific documents
with sparse paragraph-level support. MultiNews requires multi-document
synthesis. Together, they assess whether a selector trained largely from
localized evidence supervision remains useful when support is more global or
when the output requires broader aggregation. These are scope checks rather
than a second primary benchmark: we retain the same quality criterion and
report infeasible cells rather than adapting rankers or acquisition weights
per task.

\begin{itemize}
\item \textbf{NarrativeQA:} Feasibility varies across backbones, consistent with
the broader narrative integration required by this task relative to
localized-answer QA.
\item \textbf{QMSum:} All evaluated backbones retain feasibility, while the
moderate speedups indicate that meeting-level summarization benefits from
more conservative retained contexts.
\item \textbf{Qasper:} The selector transfers to long scientific documents
despite their low direct-evidence density, although achievable speedup is
smaller than on several primary QA tasks.
\item \textbf{MultiNews:} The results are more model dependent, reflecting the
broader cross-document synthesis required by multi-document summarization.
\end{itemize}

Overall, the scope results show that \method transfers beyond the six primary
tasks while preserving the strongest efficiency gains in settings where useful
evidence can be represented by a compact set of local spans. The variation on
NarrativeQA and MultiNews motivates evidence-structure-aware routing as a
natural extension rather than indicating a failure of the shared selector.
Compared with the primary benchmarks, these tasks place greater weight on
broad contextual integration, whereas the evidence-annotated training tasks
more often exhibit short, separated, but locally bounded support.

\begin{table*}[t]
\centering
\small
\setlength{\tabcolsep}{3.2pt}
\begin{tabular*}{\textwidth}{@{\extracolsep{\fill}}ll*{8}{c}}
\toprule
& & \multicolumn{2}{c}{NarrativeQA} & \multicolumn{2}{c}{QMSum}
& \multicolumn{2}{c}{Qasper$^\ddagger$} & \multicolumn{2}{c}{MultiNews} \\
\cmidrule(lr){3-4}\cmidrule(lr){5-6}\cmidrule(lr){7-8}\cmidrule(lr){9-10}
\textbf{Model} & \textbf{Method}
& \textbf{TTFT-S} & \textbf{F1}
& \textbf{TTFT-S} & \textbf{R-L}
& \textbf{TTFT-S} & \textbf{F1}
& \textbf{TTFT-S} & \textbf{R-L} \\
\midrule
\multirow{7}{*}{\rotatebox{90}{Qwen3-8B}}
& Full Prompt & 1.00$\times$ & \cellcolor{gray!15}30.7 & 1.00$\times$ & \cellcolor{gray!15}20.6 & 1.00$\times$ & \cellcolor{gray!15}48.3 & 1.00$\times$ & \cellcolor{gray!15}17.4 \\
& BGE & 1.83$\times$ & 26.9 & 1.37$\times$ & \cellcolor{gray!15}20.2 & 1.08$\times$ & \cellcolor{gray!15}47.2 & 1.48$\times$ & 15.9 \\
& LLMLingua-2 & 1.20$\times$ & 26.3 & \textbf{1.86}$\times$ & \cellcolor{gray!15}19.8 & 1.15$\times$ & \cellcolor{gray!15}46.2 & 1.43$\times$ & 15.5 \\
& LongLLMLingua & 0.42$\times$ & 27.6 & 0.51$\times$ & \cellcolor{gray!15}19.9 & 0.47$\times$ & \cellcolor{gray!15}49.1 & 0.53$\times$ & 15.8 \\
& SnapKV & \textbf{1.05}$\times$ & \cellcolor{gray!15}30.7 & 1.05$\times$ & \cellcolor{gray!15}20.6 & 1.04$\times$ & \cellcolor{gray!15}48.3 & 1.05$\times$ & 16.2 \\
& StreamingLLM & 1.06$\times$ & 27.4 & 1.06$\times$ & \cellcolor{gray!15}19.8 & 1.18$\times$ & \cellcolor{gray!15}46.6 & 1.32$\times$ & 15.8 \\
& \textbf{AtFree (Ours)} & 2.54$\times$ & 27.0 & 1.63$\times$ & \cellcolor{gray!15}19.9 & \textbf{1.31}$\times$ & \cellcolor{gray!15}46.7 & \textbf{1.08}$\times$ & \cellcolor{gray!15}16.9 \\
\midrule
\multirow{7}{*}{\rotatebox{90}{Llama-3.1-8B}}
& Full Prompt & 1.00$\times$ & \cellcolor{gray!15}21.0 & 1.00$\times$ & \cellcolor{gray!15}21.5 & 1.00$\times$ & \cellcolor{gray!15}46.1 & 1.00$\times$ & \cellcolor{gray!15}18.6 \\
& BGE & 3.31$\times$ & \cellcolor{gray!15}21.3 & 1.39$\times$ & \cellcolor{gray!15}21.6 & \textbf{1.20}$\times$ & \cellcolor{gray!15}46.5 & 1.63$\times$ & 17.0 \\
& LLMLingua-2 & 3.28$\times$ & \cellcolor{gray!15}21.0 & 2.08$\times$ & 20.0 & 1.01$\times$ & \cellcolor{gray!15}46.0 & 1.29$\times$ & 16.4 \\
& LongLLMLingua & 0.61$\times$ & \cellcolor{gray!15}21.3 & 0.51$\times$ & 20.2 & 0.47$\times$ & \cellcolor{gray!15}46.4 & 0.61$\times$ & 16.8 \\
& SnapKV & 0.46$\times$ & \cellcolor{gray!15}21.1 & 0.83$\times$ & \cellcolor{gray!15}20.6 & 0.83$\times$ & \cellcolor{gray!15}45.2 & 0.89$\times$ & 17.2 \\
& StreamingLLM & 1.04$\times$ & \cellcolor{gray!15}20.7 & 1.03$\times$ & \cellcolor{gray!15}21.0 & 1.14$\times$ & \cellcolor{gray!15}45.3 & 1.30$\times$ & 17.2 \\
& \textbf{AtFree (Ours)} & \textbf{9.67}$\times$ & \cellcolor{gray!15}22.1 & \textbf{1.79}$\times$ & \cellcolor{gray!15}20.9 & 0.95$\times$ & \cellcolor{gray!15}44.9 & 1.11$\times$ & 16.8 \\
\midrule
\multirow{7}{*}{\rotatebox{90}{Mistral-7B}}
& Full Prompt & 1.00$\times$ & \cellcolor{gray!15}29.7 & 1.00$\times$ & \cellcolor{gray!15}21.8 & 1.00$\times$ & \cellcolor{gray!15}39.0 & 1.00$\times$ & \cellcolor{gray!15}16.7 \\
& BGE & 1.38$\times$ & 26.3 & 1.63$\times$ & \cellcolor{gray!15}21.4 & \textbf{1.41}$\times$ & \cellcolor{gray!15}38.0 & \textbf{1.75}$\times$ & \cellcolor{gray!15}16.4 \\
& LLMLingua-2 & 1.24$\times$ & 27.4 & 1.70$\times$ & 20.6 & 1.03$\times$ & \cellcolor{gray!15}38.4 & 1.99$\times$ & 14.4 \\
& LongLLMLingua & 0.39$\times$ & \cellcolor{gray!15}28.4 & 0.53$\times$ & \cellcolor{gray!15}21.2 & 0.49$\times$ & \cellcolor{gray!15}38.9 & 0.85$\times$ & 15.0 \\
& SnapKV & \textbf{0.93}$\times$ & \cellcolor{gray!15}28.3 & 0.97$\times$ & \cellcolor{gray!15}21.5 & 0.97$\times$ & \cellcolor{gray!15}37.3 & 0.95$\times$ & \cellcolor{gray!15}16.2 \\
& StreamingLLM & 1.01$\times$ & 27.0 & 1.08$\times$ & \cellcolor{gray!15}21.0 & 1.23$\times$ & \cellcolor{gray!15}37.2 & 1.22$\times$ & 14.9 \\
& \textbf{AtFree (Ours)} & 1.74$\times$ & 26.4 & \textbf{1.81}$\times$ & \cellcolor{gray!15}20.7 & 1.01$\times$ & \cellcolor{gray!15}38.3 & 1.12$\times$ & \cellcolor{gray!15}16.8 \\
\bottomrule
\end{tabular*}
\caption{Supplementary results on additional LongBench datasets under the same quality-constrained sequential search used for the primary table. For each method--backbone--dataset setting, we report the first complete-split operating point satisfying $\mathrm{Score\text{-}Ret}\geq95$. When no evaluated point is feasible, the highest-score evaluated point is shown as an unshaded diagnostic. F1 denotes token F1 (\%), and R-L denotes ROUGE-L (\%). Shading marks feasible entries, and bold TTFT-S values mark the fastest feasible compressed method within each backbone--dataset block. No value is bolded when no compressed method is feasible. $\ddagger$~In-domain selector-training dataset.}
\label{tab:main_global}
\end{table*}

\subsection{Actual Retained-Token Ratios on Scope Tasks}
\label{app:scope_tokens}
Table~\ref{tab:scope_tokens} reports actual retained-token ratios relative to Full Prompt, rather than the nominal resource budget. MultiNews retains more text than NarrativeQA on all three backbones. These ratios alone do not establish feasibility: for Llama-3.1-8B, NarrativeQA retains 3\% of tokens and reaches 22.1 F1 versus 21.0 for Full Prompt, whereas MultiNews retains 14\% but reaches only 16.8 ROUGE-L versus 18.6 (approximately 90.3\% score retention). See Table~\ref{tab:main_global} for the corresponding scope results.
\begin{table}[h]
\centering\small
\begin{tabular}{lrr}\toprule
Backbone & NarrativeQA & MultiNews\\\midrule
Llama-3.1-8B & 3\% & 14\%\\
Mistral-7B & 5\% & 19\%\\
Qwen3-8B & 3\% & 14\%\\\bottomrule
\end{tabular}
\caption{Actual retained-token ratios relative to Full Prompt.}\label{tab:scope_tokens}
\end{table}

\section{Component-Ablation End-to-End TTFT}
\label{app:ablation_ttft}

Table~\ref{tab:ablation_ttft} reports the end-to-end TTFT corresponding to the component comparison in Table~3 of the main paper. Within each backbone--dataset setting, V1--V4 use the same fixed target budget $b$. Their retained-token ratios may differ because the selection policies choose different spans. The values include selection and target-model latency.

V1 applies the recall-oriented Stage~1 ranker alone. V2 performs span-level maximal marginal relevance (MMR), using the aggregated Stage~1 score as relevance and signature-token Jaccard similarity as redundancy. Its trade-off parameter $\lambda=0.7$ is selected on validation data and then fixed across datasets. V3 uses the learned Stage~2 ranker without the explicit acquisition terms in Eq.~(2) of the main paper. V4 is the complete \method policy. V2--V4 share the same Stage~1 survivors, span-candidate pool, shortlist caps, token budgets, and overlap constraints, which isolates the effect of the composition policy.

\paragraph{Ablation design.}
The component study holds the target token budget fixed within each
backbone--dataset cell, so quality differences cannot be attributed to one
variant receiving a larger prompt. V1 measures recall-oriented filtering
without composition. V2 tests whether a generic relevance--diversity trade-off
is sufficient. V3 isolates the learned set-conditioned ranker. V4 measures
the additional contribution of the explicit acquisition policy. Together,
these variants separate candidate recall, generic redundancy control, learned
marginal utility, and policy-aware greedy composition. The accompanying
end-to-end TTFT table reports the residual system-cost differences among the
matched-budget variants, allowing the quality comparison to be interpreted
together with, rather than independently of, their measured selection
overheads.

\paragraph{V2 MMR formulation.}
The MMR baseline (V2) selects spans greedily to maximize a weighted combination
of Stage~1 relevance and novelty relative to the already-selected set $S_t$.
At step $t$, for each candidate span $g$ in the shortlist, we compute
\begin{equation}
\begin{aligned}
\mathrm{MMR}(g \mid S_t)
&= \lambda \cdot \bar{r}^{(1)}(g) \\
&\quad -(1-\lambda)\cdot
\max_{g' \in S_t}
\mathrm{Jaccard}\!\left(V(g),V(g')\right),
\end{aligned}
\label{eq:mmr_score}
\end{equation}
where $\bar{r}^{(1)}(g)$ is the mean Stage~1 score over the chunks in $g$,
$V(g)$ is the set of signature tokens (length ${\geq}4$ or containing a digit)
in span $g$, and $\lambda=0.7$ balances relevance and diversity. The span with
the highest MMR score that fits the remaining budget is selected, removed from
the shortlist along with all overlapping candidates, and the process repeats.
This deterministic greedy policy isolates the benefit of explicit redundancy
control without introducing learned set-conditioned features.

\begin{table*}[t]
\centering
\small
\setlength{\tabcolsep}{4pt}
\begin{tabular}{lccc}
\toprule
\textbf{Variant} & \textbf{HotpotQA} & \textbf{MultiFieldQA\_en} & \textbf{Qasper} \\
\midrule
\multicolumn{4}{l}{\textit{Llama-3.1-8B-Instruct}} \\
V1:~~Stage~1 only        & 0.978 & \textbf{0.467} & \textbf{0.480} \\
V2:~~Stage~1 + MMR       & \textbf{0.685} & 0.539 & 0.502 \\
V3:~~Stage~1 + Stage~2   & 0.741 & 0.592 & 0.570 \\
V4:~~Full \method        & 0.774 & 0.640 & 0.582 \\
\midrule
\multicolumn{4}{l}{\textit{Mistral-7B-Instruct-v0.3}} \\
V1:~~Stage~1 only        & \textbf{0.622} & \textbf{0.357} & \textbf{0.541} \\
V2:~~Stage~1 + MMR       & 0.718 & 0.435 & 0.556 \\
V3:~~Stage~1 + Stage~2   & 0.762 & 0.466 & 0.644 \\
V4:~~Full \method        & 0.765 & 0.485 & 0.652 \\
\midrule
\multicolumn{4}{l}{\textit{Qwen3-8B}} \\
V1:~~Stage~1 only        & \textbf{0.631} & \textbf{0.387} & \textbf{0.551} \\
V2:~~Stage~1 + MMR       & 0.719 & 0.463 & 0.560 \\
V3:~~Stage~1 + Stage~2   & 0.778 & 0.487 & 0.638 \\
V4:~~Full \method        & 0.785 & 0.498 & 0.641 \\
\bottomrule
\end{tabular}
\caption{End-to-end TTFT (seconds) for the matched-budget component comparison in Table~3 of the main paper. Each backbone--dataset block uses a fixed target budget $b$ shared by V1--V4. Values include selection and target-model latency. The \textbf{bold} value marks the lowest end-to-end TTFT among V1--V4.}
\label{tab:ablation_ttft}
\end{table*}

\subsection{Bridge and Reasoning-Gap Feature Ablation}
\label{app:bridge_ablation}
We remove bridge and reasoning-gap features and retrain Stage~2 for a matched-budget comparison on Qwen3-8B. Table~\ref{tab:bridge_ablation} shows that removing these features reduces F1 by 5.3 and 4.9 points on HotpotQA and 2WikiMQA, respectively, versus 3.6 points on TriviaQA. The larger observed drops on the two multi-hop tasks support the use of these signals in complementary evidence selection; the comparison does not establish a causal effect of any individual feature.
\begin{table}[h]
\centering\small
\begin{tabular}{lrrr}\toprule
Method & HotpotQA & 2WikiMQA & TriviaQA\\\midrule
Full Prompt & 1.0/60.6 & 1.0/45.5 & 1.0/88.1\\
AtFree & 2.7/61.0 & 1.9/44.1 & 4.2/86.8\\
No bridge & 3.1/55.7 & 2.3/39.2 & 4.5/83.2\\\bottomrule
\end{tabular}
\caption{Matched-budget bridge and reasoning-gap ablation. Cells report end-to-end speedup / F1 (percentages).}\label{tab:bridge_ablation}
\end{table}

\section{Stage~1 Keep-Ratio Calibration}
\label{app:stage1_sweep}

\begin{figure*}[t]
\centering
\includegraphics[width=\textwidth]{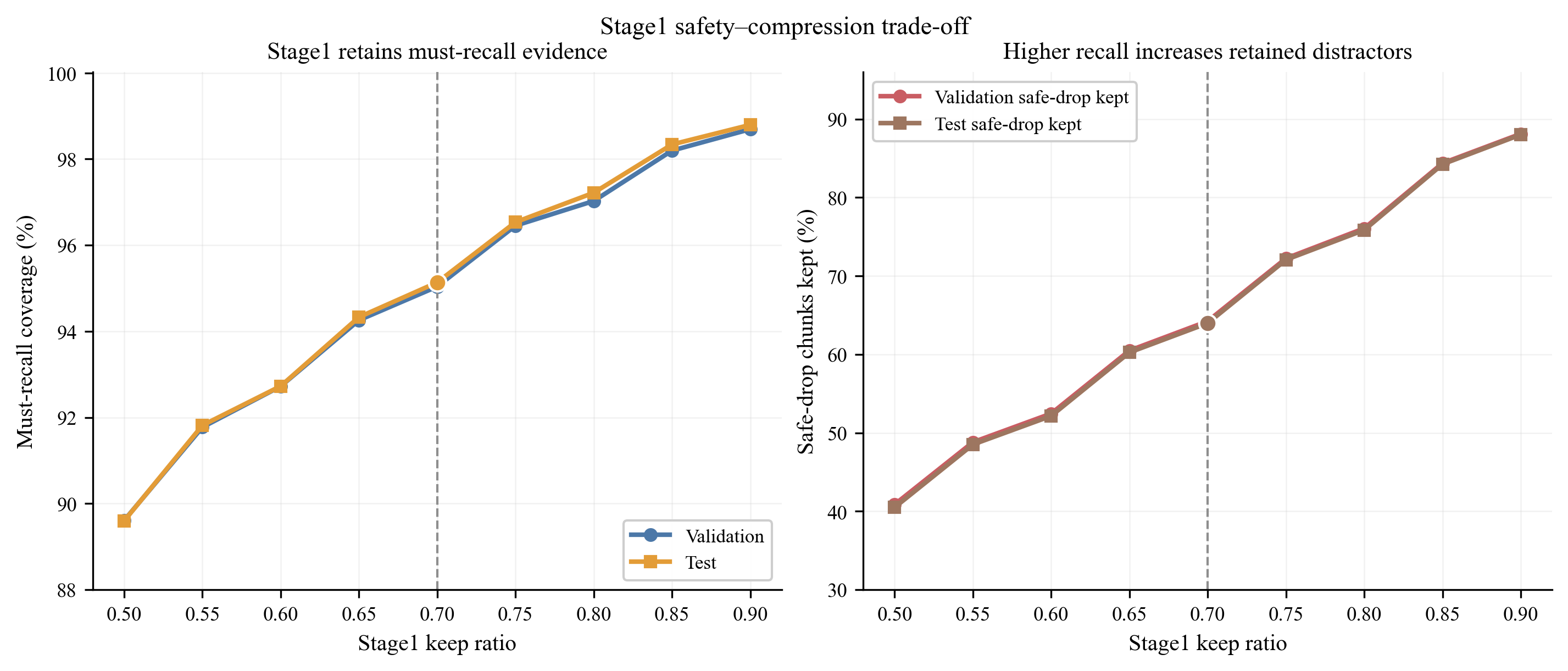}
\caption{Stage~1 recall--compression trade-off on the validation and test splits. The left panel reports must-keep recall, and the right panel shows safe-drop retention. The dashed line marks the selected keep ratio $\rho_1=0.70$.}
\label{fig:stage1_sweep}
\end{figure*}

We calibrate $\rho_1$ by sweeping from 0.50 to 0.90 in increments of 0.05 on the validation split. The selected ratio of 0.70 is the smallest evaluated value achieving at least 95\% must-keep recall, while retaining substantially fewer safe-drop chunks than higher ratios. Full-must coverage and candidate-pool size are reported as additional diagnostics.
Table~\ref{tab:stage1_sweep} summarizes the test split of 6{,}500 examples. At $\rho_1=0.70$, Stage~1 retains an average of 11.25 chunks per example, achieving 95.14\% must-keep recall and 89.90\% full-must coverage. The average candidate-pool size reflects the per-example retention rule $\lceil n_i\rho_1\rceil$.
The operating point was selected on validation. Test numbers are reported for evaluation only.

\noindent\textbf{Column definitions.}
\emph{Must-keep recall}: fraction of gold-evidence chunks retained in the Stage~1 pool.
\emph{Full-must coverage}: fraction of examples in which all gold chunks are retained.
\emph{Safe-drop retention}: fraction of chunks labeled safe-to-drop (non-gold, non-candidate chunks) that are retained in the pool. Lower retention is better for compression, although it is not a primary criterion.
\emph{Avg.\ chunks retained}: mean size of the Stage~1 candidate pool per example.

\begin{table}[t]
\centering
\small
\setlength{\tabcolsep}{4pt}
\begin{tabular}{lcccc}
\toprule
$\rho_1$ & Must-keep & Full-must & Safe-drop & Avg.\ pool \\
          & recall (\%) & coverage (\%) & retention (\%) & size \\
\midrule
0.50 & 89.60 & 79.66 & 40.50 & 8.04 \\
0.55 & 91.82 & 83.88 & 48.52 & 9.17 \\
0.60 & 92.73 & 85.40 & 52.16 & 9.66 \\
0.65 & 94.33 & 88.46 & 60.25 & 10.75 \\
\rowcolor{gray!12}
0.70 & 95.14 & 89.90 & 63.99 & 11.25 \\
0.75 & 96.53 & 92.65 & 72.07 & 12.34 \\
0.80 & 97.22 & 93.80 & 75.86 & 12.84 \\
0.85 & 98.34 & 96.24 & 84.24 & 13.95 \\
0.90 & 98.79 & 97.12 & 88.02 & 14.43 \\
\bottomrule
\end{tabular}
\caption{Stage~1 keep-ratio sweep on the test split (6{,}500 examples). Shading marks the selected operating point ($\rho_1=0.70$), chosen on validation.}
\label{tab:stage1_sweep}
\end{table}

\subsection{Ranking Objective and Retention Rule}

Stage~1 is trained as a grouped learning-to-rank problem: all chunks from one example form one ranking group, so the model learns to order competing context chunks rather than to make independent binary decisions. The supervision grade is $3$ for chunks directly aligned with gold evidence (\texttt{must\_recall}), $2$ for high-overlap auxiliary candidates, $1$ for weak-relevance chunks, and $0$ for safe-drop chunks. Let $h_1(\phi_i)$ denote the LightGBM score for chunk $i$ with the 33-dimensional deployable feature vector $\phi_i$. At inference, for an example with $n$ chunks, we retain
\begin{equation}
S_1(\rho_1)=\operatorname{TopK}_{i\in\{1,\ldots,n\}}\!
\left(h_1(\phi_i),\, k_i=\lceil \rho_1 n\rceil\right).
\label{eq:stage1_retain}
\end{equation}
The ceiling operation ensures that each example retains at least the intended fraction of chunks. We select the smallest evaluated $\rho_1$ achieving at least 95\% must-keep recall on validation. Full-must coverage provides a stricter diagnostic by measuring whether all annotated evidence chunks of an example survive Stage~1. This recall-oriented design reflects the downstream dependency: Stage~2 constructs candidate spans from the retained anchors.

\noindent Safe-drop retention is not a hard constraint but quantifies the remaining compression headroom. Increasing $\rho_1$ improves evidence recall at the cost of retaining more safe-drop chunks. At $\rho_1=0.70$, 63.99\% of safe-drop chunks remain in the test-set candidate pool, motivating further context reduction through Stage~2 composition.

\section{Candidate Construction and Online Composition}
\label{app:candidate_construction}

\subsection{Stage~1 Survivor Ordering}

Stage~1 survivors are sorted by their Stage~1 ranker score in descending order before Stage~2 candidate construction. Each chunk receives a rank index $r_i \in [0, |\mathrm{survivors}|-1]$, where rank~$0$ denotes the highest-scored chunk. The \texttt{order\_idx} field preserves each chunk's original document position and is used to enforce local-span contiguity constraints.

\subsection{Span Candidate Types}

Stage~2 constructs three local candidate types from the Stage~1 pool and, for multi-document contexts, may additionally form cross-document pairs:

\begin{itemize}
\item \textbf{Single}: A span containing exactly one chunk. The top-ranked Stage~1 survivors are always included as singleton candidates.
\item \textbf{Sliding}: A contiguous run of 2--5 adjacent chunks (adjacent in \texttt{order\_idx}). Sliding candidates are enumerated by considering all valid windows over the Stage~1 survivors.
\item \textbf{Anchor expansion}: A span formed by selecting a high-ranked anchor chunk and expanding it with nearby chunks whose consecutive \texttt{order\_idx} values differ by at most two and that satisfy local-continuity and relevance filters.
\item \textbf{Cross-document pair}: A two-anchor candidate whose anchors originate from different source documents. This type is enabled only for multi-document inputs and remains subject to the common token-cost, overlap, and shortlist constraints.
\end{itemize}

\noindent Each candidate type has its own pre-merge quota. Under the default configuration, the per-type caps are 4 single, 4 sliding, and 2 anchor candidates, followed by a merged shortlist cap of 9. MuSiQue uses a larger total cap of 48 to accommodate its longer multi-hop reasoning chains. Qasper uses a total cap of 8 together with stricter filters on non-singleton candidates, while SAMSum disables cross-document pairs.

\subsection{Span Enumeration Rules}

A valid span candidate $g$ satisfies:

\begin{enumerate}
\item \textbf{Window size}: $1 \leq |\mathrm{chunks}(g)| \leq 5$.
\item \textbf{Order-gap constraint}: After sorting the anchors in $g$ by \texttt{order\_idx}, every pair of consecutive anchors differs by at most two.
\item \textbf{Token-cost ceiling}: The span's token count $\ell(g) \leq 384$.
\item \textbf{Stage~1 rank constraint}: At least one anchor chunk must be among the top 8 Stage~1 survivors.
\end{enumerate}

\noindent The order-gap constraint allows at most one filtered chunk between consecutive anchors while preventing arbitrary long-distance span construction. When a local span contains non-contiguous anchors, its final text restores the intervening content from the original document.

\subsection{Pre-Score and Shortlist Construction}

Each candidate $g$ receives a \emph{pre-score} computed as a weighted combination of its mean Stage~1 score, query overlap, and structural features:
\begin{equation}
\mathrm{pre\text{-}score}(g) = \alpha \cdot \bar{r}^{(1)}(g) + \beta \cdot \mathrm{qo}(g) + \gamma \cdot \mathrm{bonus}(g),
\end{equation}
where $\bar{r}^{(1)}(g)$ is the mean Stage~1 ranker score over the span's chunks, $\mathrm{qo}(g)$ is the BM25-lite query-token overlap ratio, and $\mathrm{bonus}(g)$ is a dataset-specific structural bonus (e.g., higher for contiguous spans). The weights $(\alpha, \beta, \gamma)$ are fixed across datasets.

The pre-score serves two purposes:
\begin{enumerate}
\item \textbf{Candidate filtering}: On HotpotQA, a non-singleton candidate is retained only if $\mathrm{qo}(g) \geq 0.015$, $\bar{r}^{(1)}(g) \geq 0.06$, or $\mathrm{pre\text{-}score}(g) \geq -0.55$. Qasper applies stricter filters on non-singleton candidates.
\item \textbf{Shortlist ranking}: Candidates within each type are ranked by pre-score, and the top candidates up to the type-specific cap are retained in the shortlist.
\end{enumerate}

\noindent The shortlist is constructed once per example before the greedy selection loop begins.

\subsection{Online Greedy Selection}

The online selection proceeds as follows:

\begin{enumerate}
\item \textbf{Initialize}: Let $T_{\mathrm{full}}$ be the target-tokenizer length of the complete task prompt and let $T_{\mathrm{fixed}}$ denote the query and fixed template overhead. The prompt cap is $T_{\mathrm{cap}}=\lfloor bT_{\mathrm{full}}\rfloor$, and the initial context budget is $B_0=\max(0,T_{\mathrm{cap}}-T_{\mathrm{fixed}})$. Start with $S_0=\varnothing$.
\item \textbf{Recompute state features}: At each step $t$, recompute the nine selection-state features for all shortlist candidates relative to the current selected set $S_t$. These features include signature novelty $\mathrm{nov}(g, S_t)$, overlap $\mathrm{ovlp}(g, S_t)$, reasoning-gap fill $\mathrm{gap}(g, S_t)$, remaining-budget ratio, and fragmentation after adding $g$.
\item \textbf{Score candidates}: Evaluate the LightGBM Stage~2 ranker $h_2$ on each feasible candidate's feature vector (35 deployable features and three zeroed oracle-derived features) to obtain $r^{(2)}(g \mid S_t)$. Combine with the acquisition function (Eq.~(2) of the main paper) to compute $a(g \mid S_t)$.
\item \textbf{Select}: Choose the highest-scoring candidate $g_t^* = \arg\max_g a(g \mid S_t)$ that fits the remaining budget $B_t$ and does not overlap with any span in $S_t$.
\item \textbf{Update}: Add $g_t^*$ to $S_t$, remove all overlapping candidates from the shortlist, and update $B_{t+1} = B_t - \ell(g_t^*)$.
\item \textbf{Repeat}: Continue until no candidate fits the remaining budget or the maximum step count (64) is reached.
\end{enumerate}

\paragraph{Overlap and budget constraints.}

Two spans $g$ and $g'$ are considered overlapping if they share at least one chunk (by \texttt{chunk\_id}). When a span is selected, all overlapping candidates are removed from the shortlist and cannot be selected in future steps. This ensures that each chunk appears in at most one selected span.

A candidate $g$ fits the remaining budget if $\ell(g) \leq B_t$. If a candidate exceeds the budget, it is skipped without truncation. The per-step budget $B_t$ therefore tracks only the remaining context allocation after the fixed query and template overhead has been reserved. Candidate costs include the complete tokenized span contribution, including required separators, and candidates are never partially truncated.

\paragraph{Multi-document adjustment.}

For evaluation datasets with multi-document contexts (e.g., multi-hop QA tasks where each example aggregates passages from multiple Wikipedia articles), the candidate construction applies a fixed adjustment to balance single-document and cross-document span coverage. Specifically, when the context contains more than one distinct \texttt{source\_doc\_id}, cross-document pair candidates are admitted before the merged shortlist cap is applied, so that high-scoring evidence from different documents can remain represented. The adjustment changes candidate availability only. It does not modify either learned ranker or the acquisition weights. It is frozen before test evaluation and does not use test labels.

\subsection{Output Ordering and Prompt Assembly}

After the greedy selection terminates, selected spans are sorted by their minimum \texttt{order\_idx} to restore the original document order. Document boundaries are preserved using the \texttt{source\_doc\_id} field. The final compressed context is formed by concatenating the selected spans in restored order, inserting document separators where \texttt{source\_doc\_id} changes. This ordered compressed context is then combined with the query and task-specific prompt template to form the final input to the target LLM.

\section{Acquisition Function: Definitions and Weights}
\label{app:weights}

The acquisition function in Eq.~(2) of the main paper adjusts the LightGBM score $r^{(2)}(g \mid S)$ with six additive terms.
Let $V(g)$ denote the set of normalized content/signature tokens (length $\geq 4$ characters or containing a digit) in span $g$, and $V(S) = \bigcup_{g' \in S} V(g')$ the vocabulary of the already-selected set.

\begin{itemize}
\item $\mathrm{qcov}(g) = \max(\mathrm{qo}(g),\, \mathrm{qe}(g))$, where $\mathrm{qo}$ is the BM25-lite query-token overlap ratio and $\mathrm{qe}$ is the query entity overlap ratio. Range $[0,1]$.
\item $\mathrm{nov}(g, S) = |V(g) \setminus V(S)| \,/\, \max(1, |V(g)|)$. The range is $[0,1]$, and the value equals 1 when $S = \varnothing$.
\item $\mathrm{gap}(g, S) = |V(g) \cap (V_q \setminus V(S))| \,/\, \max(1, |V_q \setminus V(S)|)$, where $V_q$ is the query signature vocabulary. Range $[0,1]$.
\item $\mathrm{div}(g, S)$ equals 1 if $g$ covers a document group not yet in $S$, and it equals 0 otherwise. Document groups use \texttt{source\_doc\_id} when available. Otherwise, they are inferred from gaps in \texttt{order\_idx} $> 2$.
\item $\mathrm{ovlp}(g, S) = J\!\bigl(V(g),\, V(S)\bigr) = |V(g) \cap V(S)|\,/\,|V(g) \cup V(S)|$. Range $[0,1]$.
\item $\cost(g) = \ell(g) / B$, where $\ell(g)$ is the token length of $g$ and $B$ is the token budget. Range $(0,1]$.
\end{itemize}

\noindent Table~\ref{tab:weights} lists the fixed acquisition weights used in the reported experiments.

\begin{table}[t]
\centering
\small
\begin{tabular}{lcc}
\toprule
\textbf{Term} & \textbf{Symbol} & \textbf{Value} \\
\midrule
Stage 2 ranker score & $w_r$ & 0.26 \\
Query coverage & $w_q$ & 0.58 \\
Novelty & $w_n$ & 0.30 \\
Reasoning gap fill & $w_{rg}$ & 0.22 \\
Cross-doc diversity & $w_d$ & 0.18 \\
Overlap penalty & $w_o$ & 0.55 \\
Cost penalty & $w_c$ & 0.34 \\
\bottomrule
\end{tabular}
\caption{Acquisition-function weights used throughout the experiments. Query coverage combines query-token overlap and entity overlap.}
\label{tab:weights}
\end{table}

\section{Stage~2 Supervision: Oracle-Greedy Rollout}
\label{app:supervision}

Stage~2 training records are generated through oracle-greedy rollouts. Starting from an empty selected set ($S_0=\varnothing$), the oracle evaluates the evidence-derived marginal utility $u_t(g)$ of each feasible candidate $g$ under the current prefix $S_t$ and selects
\begin{equation}
 g_t^{*}=\arg\max_{g} u_t(g).
\end{equation}
The utility in Eq.~\ref{eq:oracle_utility} combines annotated evidence and answer coverage, state-dependent complementarity, query relevance and structure, and redundancy and token-cost penalties. The selected span extends the prefix, and the rollout proceeds for at most 64 steps per example. Each step contributes exactly one selected record and up to five filtered alternatives.

\subsection{Oracle Utility Terms}
\label{app:oracle_terms}

The offline oracle in Eq.~\ref{eq:oracle_utility} uses the weighted terms in Table~\ref{tab:oracle_terms}. Let $I(g)$ be the indices of the candidate's constituent chunks, $n_g$ their number, $T(g)$ their union of lexical tokens, and $V(g)$ their union of signature tokens. Lexical tokens are lowercased runs of alphanumeric characters and underscores (individual CJK characters are tokenized separately), retaining tokens of length at least two; signature tokens additionally require length at least four or a digit. The corresponding sets for $S_t$ are unions over its selected spans. Let $A$ be the reference-answer token set (the first answer for a list of answers), and $V_q$ the query signature set. Define $D(X)=\max(1,|X|)$ and $J(X,Y)=|X\cap Y|/D(X\cup Y)$.

\begin{table*}[t]
\centering
\small
\begin{tabularx}{\textwidth}{llrX}
\toprule
Component & Term & Weight & Definition \\
\midrule
$\mathcal E$ & Must-keep count & 6.00 & $\sum_{i\in I(g)} \mathbf{1}[c_i\text{ is annotated must-keep}]$ \\
& Answer coverage & 1.50 & $|T(g)\cap A|/D(A)$; zero if no answer tokens are available \\
\midrule
$\mathcal C$ & Signature novelty & 1.20 & $|V(g)\setminus V(S_t)|/D(V(g))$; one for an empty candidate signature set \\
& Reasoning-gap fill & 0.65 & $|V(g)\cap (V_q\setminus V(S_t))|/D(V_q\setminus V(S_t))$ \\
& Entity connectivity & 0.40 & $|V(g)\cap V(S_t)|/D(V(g))$ (lexical bridge proxy) \\
& Document novelty & 0.25 & Indicator that the candidate covers at least one previously uncovered document group \\
\midrule
$\mathcal P$ & Query semantic cosine & 0.80 & Maximum chunk-level semantic-query cosine feature \\
& Query entity overlap & 0.40 & Maximum chunk-level query-entity overlap ratio \\
& Span size & 0.30 & $\log(1+n_g)$ \\
& Candidate-type prior & 1.00 & $0.15$ (single), $0.10$ (sliding), $0.08$ (anchor), $0.12$ (cross-document pair), $0.05$ (otherwise) \\
\midrule
$\mathcal R$ & Redundancy & 2.00 & Maximum of the five overlap measures described in the text \\
& Cost pressure & 0.50 & $\ell^+(g)/B_t^+$, where $\ell^+(g)=\max(1,\ell(g))$ uses stored span cost and $B_t^+=\max(1,B_t)$ \\
& Budget violation & 0.20 & $1-\mathbf{1}[\ell^+(g)\le B_t^++10^{-9}]$ \\
& Constant offset & 1.50 & $1$ (a fixed offset, independent of the candidate) \\
\bottomrule
\end{tabularx}
\caption{Offline oracle utility terms and coefficients. Terms in the first three components are added and those in $\mathcal R$ are subtracted. These coefficients define supervision, not the online acquisition policy.}
\label{tab:oracle_terms}
\end{table*}

\noindent The redundancy measure is the maximum of (i) $|I(g)\cap I(S_t)|/D(I(g))$, (ii) $|T(g)\cap T(S_t)|/D(T(g))$, (iii) $|V(g)\cap V(S_t)|/D(V(g))$, and (iv--v) the maximum pairwise Jaccard similarity to a selected span using $T$ and $V$, respectively. Maxima over an empty selected set are zero. The offline rollout first shortlists non-overlapping candidates and rejects those whose stored token cost exceeds the remaining budget; the budget-violation term is retained here to document the implementation. The constant offset does not affect within-step ranking. Gold evidence and reference-answer tokens enter $\mathcal E$ during offline supervision. The full oracle score is never evaluated at inference, although deployable state features are reused by the online selector.

\subsection{Oracle-Relative Advantages}

The field \texttt{target\_marginal\_gain} stores a \emph{signed oracle-relative advantage}, despite its historical field name. For an unselected candidate $g$, it is the candidate's evidence-derived utility relative to the oracle choice,
\begin{equation}
 A_t(g)=u_t(g)-u_t(g_t^{*})\leq 0.
\end{equation}
Thus, a value close to zero denotes a hard, near-oracle alternative, whereas a more negative value denotes a larger utility deficit. The selected record is identified separately by \texttt{target\_keep}$=1$ and is assigned the larger of $0.05$ and the difference between the best and second-best oracle utilities (zero difference when there is only one feasible candidate), maintaining a strict positive--negative ordering. Advantages are clipped to $[-8,8]$ during record construction. Consequently, \texttt{target\_marginal\_gain} is not a raw, necessarily non-negative coverage increment, and the negative values used below are intentional.

\subsection{Relevance-Grade Mapping}

The final Stage~2 model uses \texttt{rank\_xendcg} with one ranking group per rollout step. The function \texttt{gain\_to\_relevance} maps the selected indicator and signed advantage to discrete relevance grades. The selected span (\texttt{target\_keep}$=1$) receives relevance 4. For an unselected span, let $d_t(g)=-A_t(g)\geq0$ denote its utility deficit from the oracle choice. Its relevance is
\begin{equation}
 y_t(g)=
 \begin{cases}
 3, & 0\leq d_t(g)\leq0.20,\\
 2, & 0.20<d_t(g)\leq1.5,\\
 1, & 1.5<d_t(g)\leq4.0,\\
 0, & d_t(g)>4.0.
 \end{cases}
\end{equation}
This ordering gives the highest negative grade to near-oracle alternatives and progressively lower grades to candidates with larger utility deficits. The LightGBM label-gain vector is $[0,1,3,7,15]$ for relevance grades $[0,1,2,3,4]$.

As a consistency check, the final Stage~2 model's training records contain 631{,}998 candidate rows grouped into 174{,}796 rollout steps, with exactly one grade-4 selected span per step. The observed training relevance distribution over grades 0--4 is 16.2\%, 1.6\%, 21.6\%, 32.9\%, and 27.7\%, respectively. The presence of all four negative grades confirms that the signed advantages span the intended deficit intervals rather than collapsing all negatives into the near-oracle grade.

Gold-derived targets (\texttt{target\_marginal\_gain} and \texttt{target\_keep}) are used only to construct relevance grades and are never model inputs. Three additional oracle-derived features (\texttt{must\_count}, \texttt{candidate\_count}, and \texttt{safe\_drop\_count}) are included during offline training and deterministically set to zero during online inference. Section~\ref{app:features} documents this separation.

\subsection{Oracle-Label Ablation}
\label{app:label_ablation}
We compare the evidence-derived oracle labels with relevance-only supervision and static supervision that omits the selected set. Table~\ref{tab:label_ablation} reports the additional Qwen3-8B comparison. The full oracle labels yield higher F1 on all three multi-hop tasks in this comparison, while speedups remain in the same general range. These results isolate the supervision design rather than the bridge-feature removal in Section~\ref{app:bridge_ablation}.
\begin{table}[!ht]
\centering\small\setlength{\tabcolsep}{3pt}
\begin{tabular}{lrrr}\toprule
Task & Full oracle & Relevance only & Static\\\midrule
HotpotQA & 2.7/61.0 & 2.8/56.6 & 2.6/58.4\\
2WikiMQA & 1.9/44 & 2.1/41.3 & 1.9/40.2\\
MuSiQue & 2.5/34 & 3.0/27 & 2.1/31\\\bottomrule
\end{tabular}
\caption{Oracle-label ablation on Qwen3-8B. Cells report end-to-end speedup / F1 (percentages), at the precision of the additional evaluation record.}\label{tab:label_ablation}
\end{table}

\section{Implementation Hyperparameters}
\label{app:impl}

\begin{table}[t]
\centering
\small
\begin{tabular}{lc}
\toprule
\textbf{Parameter} & \textbf{Value} \\
\midrule
Max chunk size (tokens) & 200 \\
Stage~2 window (max anchor chunks per span) & 5 \\
Per-span token-cost ceiling & 384 tokens \\
Stage~1 keep ratio $\rho_1$ & 0.70 \\
Oracle rollout max steps & 64 \\
Hard negatives per step & 5 \\
\bottomrule
\end{tabular}
\caption{Fixed implementation hyperparameters used in all reported experiments.}
\label{tab:impl}
\end{table}

\section{Stage~1 Complete Feature Dictionary}
\label{app:stage1_features}

Stage~1 uses 33 deployable input features computed from the query, chunk text, and chunk position. Table~\ref{tab:stage1_feature_dict} provides the complete feature dictionary. All features are attention-free: they do not access target-model hidden states, attention weights, KV cache, or logits. Gold evidence is used only to construct ranking targets during training and is never part of the feature vector.

\begin{table*}[t]
\centering
\fontsize{8}{9.5}\selectfont
\setlength{\tabcolsep}{3pt}
\begin{tabular}{rlp{8.5cm}c}
\toprule
\textbf{\#} & \textbf{Feature Name} & \textbf{Description} & \textbf{Group} \\
\midrule
1 & \texttt{idf\_query\_term\_overlap} & IDF-weighted query term coverage ratio & Query relevance \\
2 & \texttt{exact\_phrase\_overlap} & Binary: 1 if chunk contains exact query phrase (2--4 tokens) & Query relevance \\
3 & \texttt{query\_bigram\_overlap} & Query bigram overlap ratio & Query relevance \\
4 & \texttt{question\_keyword\_coverage} & Unique query content-word coverage ratio & Query relevance \\
5 & \texttt{query\_entity\_overlap} & Query entity overlap ratio (NER-based) & Entity cues \\
6 & \texttt{query\_entity\_density} & Query entity density (entities per word) & Entity cues \\
7 & \texttt{number\_date\_overlap} & Max of numeric overlap and date-pattern ratio & Factual cues \\
8 & \texttt{rule\_based\_answer\_type\_match} & Rule-based answer-type heuristic (who/when/where) & Factual cues \\
9 & \texttt{log\_chunk\_length} & $\log(1 + \text{char count})$ & Structure \\
10 & \texttt{relative\_chunk\_position} & Normalized position in document (0--1) & Structure \\
11 & \texttt{title\_or\_heading\_overlap} & Section title query overlap ratio & Structure \\
12 & \texttt{stage1\_score\_max} & Max of query overlap, TF-IDF, and pre-scores & Aggregate \\
13 & \texttt{span\_pre\_score} & Weighted combination of Stage~1 signals & Aggregate \\
14 & \texttt{cost\_normalized\_prescore} & Pre-score divided by log chunk length & Aggregate \\
15 & \texttt{entity\_connectivity\_score} & Entity overlap with previous chunk & Continuity \\
16 & \texttt{entity\_richness\_score} & Entity ratio (entities / unique content words) & Entity cues \\
17 & \texttt{summary\_cue\_score} & Summary/conclusion section and discourse markers & Structure \\
18 & \texttt{tfidf\_query\_cosine} & TF-IDF cosine similarity with query & Query relevance \\
19 & \texttt{bridge\_score} & Bridge support heuristic (multi-hop QA) & Factual cues \\
20 & \texttt{bm25\_query\_score} & $\log(1 + \text{BM25-lite score})$ & Query relevance \\
21 & \texttt{query\_tf\_ratio} & Query term frequency ratio in chunk & Query relevance \\
22 & \texttt{local\_peak\_query\_overlap} & Max query overlap in local 3-chunk window & Continuity \\
23 & \texttt{neighbor\_query\_overlap\_max} & Max query overlap of immediate neighbors & Continuity \\
24 & \texttt{cross\_block\_dup\_ratio} & Token-set overlap with all previous chunks & Redundancy \\
25 & \texttt{feat\_chargram\_query\_cosine} & Character n-gram cosine with query (n=3--5) & Query relevance \\
26 & \texttt{feat\_chargram\_tail\_cosine} & Character n-gram cosine with prompt tail & Continuity \\
27 & \texttt{feat\_chargram\_prev\_cosine} & Character n-gram cosine with previous chunk & Continuity \\
28 & \texttt{feat\_query\_overlap} & Query content-word overlap ratio (baseline) & Query relevance \\
29 & \texttt{feat\_query\_entity\_overlap\_ratio} & Query entity overlap (alternative formulation) & Entity cues \\
30 & \texttt{feat\_high\_info\_ratio} & Unique content ratio + high-IDF ratio & Information density \\
31 & \texttt{feat\_risk\_density} & Risk cue density (dates, money, conditions, negations) & Factual cues \\
32 & \texttt{local\_peak\_risk\_density} & Max risk density in local 3-chunk window & Factual cues \\
33 & \texttt{neighbor\_risk\_density\_max} & Max risk density of immediate neighbors & Factual cues \\
\bottomrule
\end{tabular}
\caption{Complete 33-dimensional Stage~1 feature dictionary. All features are computed from the query, chunk text, chunk position, and local context. No feature accesses target-model internal states, attention weights, or gold evidence labels. Missing values are replaced by 0. Features are not normalized or standardized.}
\label{tab:stage1_feature_dict}
\end{table*}

\noindent\textbf{Feature groups.} The 33 features are organized into seven conceptual groups: (1)~\emph{Query relevance} (10 features): lexical overlap, TF-IDF, BM25, phrase matching, and character n-gram similarity. (2)~\emph{Entity cues} (4 features): named-entity extraction, query entity overlap, and entity density. (3)~\emph{Factual cues} (5 features): dates, numbers, risk cues (negations, conditions, exceptions), and answer-type heuristics. (4)~\emph{Structure} (4 features): chunk length, position, section title, and summary/conclusion markers. (5)~\emph{Continuity} (5 features): overlap with previous chunk, local peak statistics, and prompt-tail similarity. (6)~\emph{Redundancy} (1 feature): cross-block token duplication. (7)~\emph{Aggregate} (4 features): pre-computed combination scores that provide alternative aggregations of the primary signals.

\noindent\textbf{Character n-gram features.} Three features (\texttt{feat\_chargram\_*}) use character-level 3--5-grams with cosine similarity. These are computed offline on CPU during feature extraction and do not require an auxiliary neural model at inference.

\noindent\textbf{Risk density.} Risk cues include dates, monetary amounts, percentages, version strings, negation/exception phrases (e.g., ``not'', ``except'', ``prohibit''), conditional markers (``if'', ``when''), and API/path-like strings. The risk density is the count of such patterns normalized by token count, capturing chunks with decision-critical or constrained information.

\noindent When a candidate span exceeds the remaining budget, it is skipped (not truncated).

\subsection{Dataset-Level Configuration Branches}
\label{app:dataset_config}

All datasets share the same learned ranker parameters, Stage~2 composer,
and acquisition-function weights. Dataset-specific configuration is limited to
frozen candidate-construction and filtering rules and shortlist caps.
HotpotQA applies a candidate pre-filter on the feature \texttt{feat\_query\_overlap}
(token-level unigram overlap between the query and the span).
A single span is retained only if \texttt{feat\_query\_overlap}~$\geq 0.015$,
its Stage~1 score~$\geq 0.06$, or its pre-score~$\geq -0.55$.
SAMSum excludes cross-document candidate pairs.
MuSiQue uses a shortlist cap of $48$, compared with the default cap of~$9$.
The shortlist cap is applied to the Stage~2 span-candidate pool
(constructed from Stage~1 survivors) before the Stage~2 scorer runs.
It does not alter the Stage~1 keep ratio $\rho_1 = 0.70$.
2WikiMQA and all remaining datasets use the default configuration.
Stage~2 remains active in all reported non-ablation experiments.
No learned ranker parameters or acquisition-function weights are tuned per dataset.

\begin{table}[t]
  \centering
  \small
  \setlength{\tabcolsep}{3pt}
  \begin{tabularx}{\columnwidth}{lXcc}
  \toprule
  \textbf{Dataset} & \textbf{Candidate rule} & \textbf{Cap} & \textbf{Stage~2} \\
  \midrule
  HotpotQA & query-overlap $\geq 0.015$, Stage~1 score $\geq 0.06$, or pre-score $\geq -0.55$ & 9 & active \\
  MuSiQue  & default & 48 & active \\
  Qasper  & stricter non-singleton filters & 8 & active \\
  SAMSum   & exclude cross-document pairs & 9 & active \\
  Others   & default & 9 & active \\
  \bottomrule
  \end{tabularx}
  \caption{Dataset-level candidate-construction and filtering rules.
  All other Stage~2 parameters are shared across datasets.}
  \label{tab:dataset_config}
\end{table}

\section{Feature Schemas}
\label{app:features}

Stage~1 uses 33 deployable input features and gold evidence only to construct ranking targets. The Stage~2 ranker is trained with 38 features, comprising 35 deployable features computed from the query, input context, Stage~1 outputs, and current selection state, together with three oracle-derived features (\texttt{must\_count}, \texttt{candidate\_count}, and \texttt{safe\_drop\_count}). During online inference, the three oracle-derived features are deterministically set to zero, so evidence selection requires no ground-truth labels. The supervision targets (\texttt{target\_marginal\_gain} and \texttt{target\_keep}) are never model inputs. Missing deployable values are replaced by 0, and features are not standardized. Table~\ref{tab:stage2_features} lists the 35 deployable features. Although the trained model retains 38 input dimensions, only 35 features carry sample-dependent information during deployment.

\begin{table*}[t]
\centering
\fontsize{8}{9.5}\selectfont
\setlength{\tabcolsep}{3pt}
\begin{tabular}{rllp{6cm}c}
\toprule
\textbf{\#} & \textbf{Feature Name} & \textbf{Group} & \textbf{Description} & \textbf{Role} \\
\midrule
1 & \texttt{window\_len} & Structure & Number of chunks in span & Deployed input \\
2 & \texttt{span\_len} & Structure & Actual span length (may differ from window if non-contiguous) & Deployed input \\
3 & \texttt{span\_token\_cost} & Cost & Total token cost of span & Deployed input \\
4 & \texttt{span\_token\_ratio} & Cost & Span tokens / total pool tokens & Deployed input \\
5 & \texttt{span\_rank\_min} & Stage~1 & Min Stage~1 rank among span chunks & Deployed input \\
6 & \texttt{span\_rank\_max} & Stage~1 & Max Stage~1 rank among span chunks & Deployed input \\
7 & \texttt{span\_rank\_ratio\_min} & Stage~1 & Min normalized rank ratio (rank/pool size) & Deployed input \\
8 & \texttt{span\_rank\_ratio\_mean} & Stage~1 & Mean normalized rank ratio & Deployed input \\
9 & \texttt{span\_stage1\_score\_mean} & Stage~1 & Mean Stage~1 ranker score & Deployed input \\
10 & \texttt{span\_stage1\_score\_max} & Stage~1 & Max Stage~1 ranker score & Deployed input \\
11 & \texttt{span\_query\_overlap\_mean} & Query & Mean query token overlap (BM25-lite) & Deployed input \\
12 & \texttt{span\_query\_overlap\_max} & Query & Max query token overlap & Deployed input \\
13 & \texttt{span\_query\_sem\_mean} & Query & Mean semantic query cosine (if available) & Deployed input \\
14 & \texttt{span\_query\_sem\_max} & Query & Max semantic query cosine & Deployed input \\
15 & \texttt{span\_query\_entity\_mean} & Query & Mean query entity overlap ratio & Deployed input \\
16 & \texttt{span\_query\_entity\_max} & Query & Max query entity overlap ratio & Deployed input \\
17 & \texttt{span\_risk\_density\_mean} & Density & Mean information-risk density & Deployed input \\
18 & \texttt{span\_high\_info\_mean} & Density & Mean high-information token ratio & Deployed input \\
19 & \texttt{span\_continuity\_bonus} & Structure & Bonus for contiguous span types (sliding, anchor) & Deployed input \\
20 & \texttt{span\_pre\_score} & Score & Pre-computed span score combining Stage~1 and structure & Deployed input \\
21 & \texttt{span\_remaining\_budget\_ratio} & State & Remaining budget / total budget & Deployed input \\
22 & \texttt{span\_cost\_vs\_remaining\_budget} & State & Span cost / remaining budget & Deployed input \\
23 & \texttt{span\_selected\_token\_ratio} & State & Selected tokens / total tokens so far & Deployed input \\
24 & \texttt{span\_selected\_span\_ratio} & State & Selected spans / pool size & Deployed input \\
25 & \texttt{span\_overlap\_with\_selected} & State & Max overlap with already-selected spans & Deployed input \\
26 & \texttt{span\_signature\_novelty} & State & Novel signature tokens / span signature tokens & Deployed input \\
27 & \texttt{span\_gap\_to\_nearest\_selected} & State & Min positional gap to any selected span & Deployed input \\
28 & \texttt{span\_fragmentation\_after} & State & Estimated fragmentation if span is added & Deployed input \\
29 & \texttt{span\_fits\_budget} & State & Binary: 1 if span fits remaining budget & Deployed input \\
30 & \texttt{span\_entity\_connectivity} & Reasoning & Entity overlap with already-selected spans & Deployed input \\
31 & \texttt{span\_cross\_doc\_pair} & Structure & Binary: 1 if span is cross-document pair type & Deployed input \\
32 & \texttt{span\_doc\_coverage} & Structure & Number of distinct documents covered by span & Deployed input \\
33 & \texttt{span\_order\_span} & Structure & Order-index span (max - min + 1) & Deployed input \\
34 & \texttt{span\_cross\_doc\_novelty} & State & Binary: 1 if span introduces new document & Deployed input \\
35 & \texttt{span\_reasoning\_gap\_fill} & Reasoning & Query tokens in span but not yet selected & Deployed input \\
\bottomrule
\end{tabular}
\caption{Complete dictionary of the 35 deployable Stage~2 features. Every listed feature is computed from the query, context, Stage~1 outputs, or current selection state without gold evidence or target-model access. Three additional oracle-derived features are included during training and set to zero during inference.}
\label{tab:stage2_features}
\end{table*}

\subsection{Semantic Features}
\label{app:semantic_features}

Two Stage~2 features (\texttt{span\_query\_sem\_mean}, \texttt{span\_query\_sem\_max}) aggregate offline-precomputed semantic similarity scores when available. These scores are computed on CPU during candidate construction and do not require an auxiliary neural forward pass at inference. When precomputed scores are unavailable, these features default to 0.

\section{Feature-Importance and Audit Protocol}
\label{app:diagnostics}

Table~5 of the main paper uses different importance estimators appropriate to the two rankers. Stage~1 values are normalized LightGBM gain importance. Stage~2 values are permutation importance computed over the 35 deployable features, with the three oracle-derived features fixed to zero, and normalized across the reported features. Supervision targets are excluded from both calculations. The resulting values describe predictive reliance under the evaluated distribution and should not be interpreted as causal effects.

Instance-level selection logs support provenance and failure analysis without accessing target-model attention, hidden states, or KV-cache values.

\section{Training Datasets and Evidence Sources}
\label{app:training_data}

The AtFree selector is trained on four evidence-annotated datasets: HotpotQA, 2WikiMultiHopQA (2WikiMQA), MuSiQue, and Qasper. These datasets provide explicit gold evidence in the form of supporting facts, supporting passages, or supporting paragraphs. The remaining six evaluation datasets (TriviaQA, NarrativeQA, SAMSum, MultifieldQA\_en, QMSum, MultiNews) are used only for evaluation and do not contribute to selector training.

\subsection{Evidence Annotation and Label Construction}

For the four training datasets, Stage~1 marks gold-evidence chunks and high-overlap auxiliary candidates as positive and assigns graded relevance labels to the remaining chunks. A chunk is labeled as \texttt{must\_recall}~$=1$ if it contains any portion of a gold supporting fact or passage. A chunk is labeled as \texttt{candidate\_recall}~$=1$ if it exhibits high answer overlap (threshold 0.85) or query overlap (threshold 0.18). The Stage~1 ranker is trained with graded relevance labels: \texttt{must\_recall} chunks receive relevance~$=3$, \texttt{candidate\_recall} chunks receive relevance~$=2$, weak-relevance chunks receive relevance~$=1$, and safe-drop chunks receive relevance~$=0$. Stage~2 uses marginal-gain supervision derived from oracle-greedy rollouts as described in Section~\ref{app:supervision}.

For evaluation-only datasets without explicit evidence annotations, gold answers are used only for evaluation metrics (F1, EM, ROUGE-L), not for selector training.

\subsection{Qasper Visual-Evidence Filtering}

During selector-training inventory construction, Qasper examples whose gold evidence references figures, tables, charts, or appendices are excluded from the training data to ensure the text-only selector does not learn spurious associations with visual content. This filtering applies to supervision construction only. The reported Qasper evaluation results use the full unfiltered evaluation set. Out of 2{,}322 raw Qasper training examples, 1{,}408 were retained and 914 were excluded (913 visual-or-table support, 1 visual-or-table reference).

\subsection{Train-Test Split Isolation}

For the four training datasets, train/validation/test splits are partitioned by \texttt{conversation\_id} to ensure no sample-level leakage. Exact sample-ID and document-ID overlap between train and test splits is zero. Some datasets exhibit support-title or context-hash overlap due to shared background documents (e.g., Wikipedia articles reused across different questions), which is disclosed as document-level overlap rather than sample leakage. Qasper shows repeated generic question templates (e.g., ``How was the dataset collected?'') across different papers, which is disclosed as template overlap.

\section{System Configuration and TTFT Measurement}
\label{app:system}

All reported latency measurements were conducted on a single-GPU setup with an NVIDIA A100-SXM4-40GB GPU. The selector runs on CPU. Generation uses bfloat16 precision for LLM inference and float32 for LightGBM rankers.

SnapKV uses FlashAttention-2 on Qwen3-8B and Mistral-7B. On Llama-3.1-8B, SnapKV uses eager attention due to incompatibility with FlashAttention-2. StreamingLLM operates through a target-model KV-eviction hook, retaining four initial sink tokens and a rolling window of recent KV states. For Qwen3-8B, we adapt this hook to the Qwen2 attention interface used by the backbone implementation. These architecture-specific changes affect only baseline integration and do not alter the shared prompt, decoding, evaluation-sample, or budget settings.

\subsection{Reproducibility Environment}

The archived environment uses PyTorch 2.5.1 (CUDA 12.1), Transformers 5.12.1, LightGBM 4.6.0, and FlashAttention 2.8.3. CPU-side selection uses eight library threads (OpenMP, MKL, OpenBLAS, and NumExpr), with tokenizer parallelism disabled during timing. The CPU model and system RAM were not recorded.

\subsection{Timing Protocol}

\paragraph{Primary-table timing.}
End-to-end time-to-first-token (E2E TTFT) in Table~1 of the main paper is measured as the per-example mean from one complete pass over the fixed evaluation set on an NVIDIA A100-SXM4-40GB GPU. E2E TTFT includes online selection or preprocessing latency and target-model TTFT. AtFree performs selection on CPU; neural baselines use their respective implementations. The reported TTFT speedup is the ratio of Full Prompt E2E TTFT to compressed method E2E TTFT, computed separately for each dataset and model. Full Prompt serves as the quality and latency reference.

\paragraph{Controlled latency breakdown.}
Table~2 of the main paper decomposes controlled end-to-end TTFT at the selected operating points into online preprocessing and target-model TTFT on Qwen3-8B for HotpotQA and TriviaQA. Each method--dataset setting is evaluated on the same 200 examples. Five untimed warm-up examples precede measurement. Each setting is measured in three passes, and the mean is reported. All coefficients of variation in this repeated-run comparison are below 2.1\%.

E2E TTFT is measured as the sum of two components:
\begin{enumerate}
\item \textbf{Selection latency} (\texttt{avg\_select\_context\_s}): Preprocessing, Stage~1 ranking, Stage~2 candidate construction and greedy selection, and prompt assembly. Measured on CPU.
\item \textbf{LM TTFT} (\texttt{avg\_lm\_ttft\_s}): Target-LLM prefill and first-token generation. Measured on GPU with \texttt{torch.cuda.synchronize()} before and after generation to ensure accurate timing.
\end{enumerate}

For Full Prompt, the ``Selection latency'' field measures prompt construction and tokenization overhead only, as no compression is performed.

All methods use identical tokenization, prompt templates, and generation settings (greedy decoding, official LongBench generation configuration).

\section{Baseline Operating-Point Parameterization}
\label{app:baseline_params}

Each baseline method has a native control parameter that is mapped to the unified budget ratio $b \in [0.1, 0.9]$ used in the main-paper operating-point selection protocol. Table~\ref{tab:baseline_params} summarizes the mapping and pilot grid for each method.

\begin{table}[h]
\centering
\scriptsize
\setlength{\tabcolsep}{2pt}
\renewcommand{\arraystretch}{1.05}
\begin{tabularx}{\columnwidth}{@{}p{1.8cm}Xp{1.6cm}@{}}
\toprule
\textbf{Method} & \textbf{Native control} & \textbf{Pilot grid} \\
\midrule
AtFree & Prompt-token budget ratio $b$ & 0.1--0.9, step 0.2 \\
BGE & Top-ranked chunks until cumulative tokens reach $b$ & 0.1--0.9, step 0.2 \\
LLMLingua-2 & Target retained-token ratio & 0.1--0.9, step 0.2 \\
LongLLMLingua & Coarse-to-fine retained-token ratio & 0.1--0.9, step 0.2; plus 1.0 \\
Provence & Sentence pruning followed by token-budget fitting & 0.1--0.9, step 0.2 \\
RECOMP & Ranked chunk selection under context-token budget $b$ & 0.1--0.9, step 0.2 \\
SnapKV & \texttt{max\_capacity\_prompt} $=b\times$ source tokens & 0.1--0.9, step 0.2; plus 1.0 \\
StreamingLLM & Four sink tokens plus a recent window determined by $b$ & 0.1--0.9, step 0.2; plus 1.0 \\
\bottomrule
\end{tabularx}
\caption{Baseline operating-point parameterization. Each dataset is first evaluated on a fixed 10\% pilot subset at the listed pilot grid. The smallest pilot point $b_p$ satisfying $\mathrm{Score\text{-}Ret} \geq 95$ localizes the quality threshold. Sequential evaluation on the complete task split starts from $\max(0.1, b_p - 0.1)$ and increases in increments of 0.1 until the quality constraint is met. The first feasible point on the complete split is reported in the primary table. A listed point of 1.0 is an uncompressed reference only and is excluded from operating-point selection.}
\label{tab:baseline_params}
\end{table}

\subsection{Implementation of Provence and RECOMP}

\paragraph{Provence.} We use the Bergen implementation of Provence with the pretrained \texttt{naver/provence-reranker-debertav3-v1} checkpoint. The supplied chunks serve as input passages for query-conditioned sentence pruning, with titles retained and passage reordering disabled. The pruned text is subsequently fitted to the context-token budget determined by $b$ using the target-model tokenizer.

\paragraph{RECOMP.} We adapt the extractive RECOMP checkpoint \texttt{fangyuan/nq\_extractive\_compressor} to the same chunk pool. The query and chunks are encoded independently using attention-mask-aware mean pooling and $\ell_2$ normalization. Chunks are ranked by cosine similarity to the query and selected under the context-token budget. The selected chunks are restored to their original order before final prompt-budget fitting.

For both methods, the nominal context budget is computed as $B_c=\max(1,\operatorname{round}(bT_c))$, where $T_c$ is the total token cost of the supplied chunks. Both methods use the shared prompt-construction and evaluation protocol, and their online selection time is included in end-to-end TTFT.

\subsection{Operating-Point Selection Protocol}

For each method, a fixed 10\% pilot subset shared across methods identifies the smallest pilot budget $b_p$ satisfying $\mathrm{Score\text{-}Ret}\geq95$ on the grid in Table~\ref{tab:baseline_params}. Sequential evaluation on the complete task split, including pilot examples, starts from $\max(0.1,b_p-0.1)$ and increases $b$ in increments of 0.1 until the quality constraint is met. We report the first feasible evaluated point and mark settings without feasible evaluated points as infeasible. A pilot value of 1.0 is an uncompressed diagnostic reference only.

The normalized budget $b$ controls retained input tokens or KV-cache capacity according to each method's native representation; equal ratios need not imply equal selector work. All methods are compared using the same quality threshold and end-to-end TTFT, including online preprocessing costs. Section~\ref{app:heldout_protocol} separately evaluates budget transfer to disjoint examples.

\subsection{Nominal versus Realized Retention}
Table~\ref{tab:primary_retention} reports the nominal budgets and realized raw and truncated token-retention ratios for Qwen3-8B. The normalized task scores (Score-Ret/100) are rounded and are not used to reconstruct feasibility decisions. These ratios complement the primary results without extrapolating to other backbones.
\begin{table}[!ht]
\centering\small\setlength{\tabcolsep}{3pt}
\begin{tabular}{lrrrr}\toprule
Task & $b$ & Score-Ret/100 & Raw & Trunc.\\\midrule
HotpotQA & .3 & 1.01 & .284 & .283\\
MuSiQue & .4 & .97 & .389 & .387\\
MultiFieldQA\_en & .3 & .98 & .290 & .289\\
TriviaQA & .1 & .98 & .093 & .092\\
2WikiMQA & .3 & .97 & .301 & .299\\
SAMSum & .2 & .95 & .191 & .191\\\bottomrule
\end{tabular}
\caption{Recorded nominal budgets and realized retention ratios for AtFree on the six Qwen3-8B primary tasks. Raw and Trunc. denote raw and truncated token-retention ratios.}\label{tab:primary_retention}
\end{table}

\newpage
\section{Additional Backbone and Baseline Comparisons}
\label{app:additional_backbones}
\subsection{Quantized Qwen3-32B}
We additionally evaluate a 4-bit Qwen3-32B on one A100-40GB GPU. Table~\ref{tab:qwen32} reports the end-to-end speedup and task score for each method. AtFree is faster than BGE on five of the six tasks. Based on the displayed scores, AtFree meets the 95\% retention criterion on all six tasks. These results are separate from the 17 primary backbone--dataset pairs.
\begin{table}[!ht]
\centering\scriptsize\setlength{\tabcolsep}{2pt}
\begin{tabular}{lrrrrr}
\toprule
Task & Full & BGE & LL2 & SnapKV & AtFree\\\midrule
HotpotQA & 1.00/58.9 & 2.67/59.6 & 0.37/60.1 & 0.98/58.6 & 2.95/59.6\\
MuSiQue & 1.00/39.7 & 3.67/40.5 & 0.38/42.3 & 0.99/39.4 & 4.41/39.6\\
MultiFieldQA\_en & 1.00/53.8 & 2.37/52.0 & 0.36/49.7$^\dagger$ & 0.99/50.6$^\dagger$ & 2.81/52.7\\
TriviaQA & 1.00/89.6 & 3.08/89.0 & 0.46/86.8 & 0.99/89.9 & 4.48/88.5\\
2WikiMQA & 1.00/53.2 & 2.40/54.4 & 0.39/54.8 & 1.00/52.5 & 2.37/54.6\\
SAMSum & 1.00/46.4 & 1.79/45.1 & 0.36/44.1 & 0.99/45.9 & 3.40/44.3\\
\bottomrule\end{tabular}
\caption{Additional 4-bit Qwen3-32B experiment. LL2 denotes LLMLingua-2. Each cell reports end-to-end speedup / task score (token F1 or ROUGE-L for SAMSum, in percentages). $^\dagger$ The marked scores are below 95\% retention relative to Full Prompt (as computed from the displayed values).}\label{tab:qwen32}
\end{table}
\newpage
\subsection{Comparison with RAM}
We compare against the released RAM-Qwen3-4B checkpoint using Qwen3-4B-Instruct-2507 as the shared backbone. RAM~\citep{ram} combines retained text and compressed representations, whereas AtFree selects text before the unmodified target model processes it. AtFree achieves higher end-to-end speedups on all six tasks in Table~\ref{tab:ram_compare}; its task scores differ from RAM by at most 1.2 points. Relative to Full Prompt, the displayed AtFree score on MultiFieldQA\_en falls below the 95\% retention criterion. This comparison is reported separately because it uses a different backbone. COMI is discussed in the related work but is not evaluated here because pretrained weights were unavailable for the comparison.
\begin{table}[!ht]
\centering\scriptsize\setlength{\tabcolsep}{2pt}
\begin{tabular}{lrrr}
\toprule
Task & Full & RAM & AtFree\\\midrule
HotpotQA & 1.00/58.7 & 2.53/57.9 & 3.01/57.2\\
MuSiQue & 1.00/25.6 & 1.63/25.3 & 1.80/26.5\\
MultiFieldQA\_en & 1.00/52.1 & 2.11/48.1 & 2.73/48.7\\
TriviaQA & 1.00/87.1 & 1.61/84.1 & 5.28/83.5\\
2WikiMQA & 1.00/43.6 & 1.74/44.7 & 1.77/44.7\\
SAMSum & 1.00/35.4 & 2.41/33.7 & 3.80/34.0\\
\bottomrule\end{tabular}
\caption{RAM comparison on Qwen3-4B-Instruct-2507. Cells report end-to-end speedup / task score (percentages).}\label{tab:ram_compare}
\end{table}

\end{document}